\documentclass[10pt,twocolumn,letterpaper]{article}

\usepackage[pagenumbers]{cvpr} %

\usepackage{multirow}
\usepackage{colortbl}
\newcommand{\rkone}[1]{\cellcolor{red!25}#1}
\newcommand{\rktwo}[1]{\cellcolor{orange!25}#1}
\newcommand{\rkthree}[1]{\cellcolor{yellow!30}#1}
\usepackage{caption}
\usepackage{xspace}

\newif\ifshowhess
\showhesstrue

\newcommand{\vggto}{VGGT-$\Omega$\xspace}
\newcommand{\pithree}{$\pi^3$\xspace}
\newcommand{\Sset}{\mathcal{S}}
\newcommand{\Tset}{\mathcal{T}}

\renewcommand{\topfraction}{0.9}
\renewcommand{\dbltopfraction}{0.9}

\renewcommand{\floatpagefraction}{0.85}
\renewcommand{\dblfloatpagefraction}{0.85}
\newcommand{\papertitle}{ASAP-3R: Towards Training-Free Extreme Sparsity\\in Geometric Foundation Models}
\newcommand{\ours}{ASAP-3R\xspace}

\usepackage{algorithm}
\usepackage{algorithmic}
\usepackage{float}
\usepackage{placeins}
\makeatletter\providecommand\captionof[1]{\def\@captype{#1}\caption}\makeatother

\definecolor{cvprblue}{rgb}{0.21,0.49,0.74}
\usepackage[pagebackref,breaklinks,colorlinks,allcolors=cvprblue]{hyperref}

\title{\papertitle}

\author{%
Ryan Lu\textsuperscript{1}\quad
Yuchen Zhang\textsuperscript{2}\quad
Jianing Yang\textsuperscript{1}\quad
Wenshan Wang\textsuperscript{2}\quad
Joyce Chai\textsuperscript{1}\quad
Sebastian Scherer\textsuperscript{2}\\
{\small\textsuperscript{1}University of Michigan\qquad
\textsuperscript{2}Carnegie Mellon University}\\
{\small\href{https://asap3r.github.io/}{\color{cvprblue}\texttt{https://asap3r.github.io/}}}
}

\begin{document}
\twocolumn[{%
\renewcommand\twocolumn[1][]{#1}%
\maketitle
\vspace{-3.0em}
\begin{center}
\begin{minipage}[c]{0.43\textwidth}\centering\includegraphics[width=\linewidth,alt={Scatter plot of pose AUC@3 against speedup over dense attention at 500 views on TUM-dynamics with VGGT-Omega. The red curve for ASAP-3R at budgets from 2 to 40 percent lies above and to the right of FastVGGT, AVGGT, SAF3R and SparseVGGT; dense VGGT-Omega is a star at 1x.}]{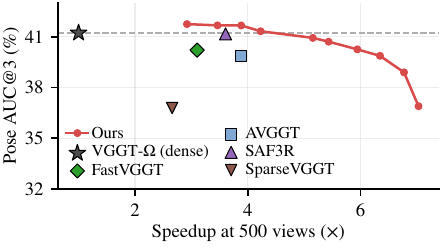}\end{minipage}\hfill
\begin{minipage}[c]{0.55\textwidth}\centering\includegraphics[width=\linewidth,alt={Point-cloud reconstruction of the Tanks and Temples Courthouse by ASAP-3R, with bars comparing latency at 512 views: dense DA3 75.1 s, FastDA3 24.3 s, ASAP-3R 12.1 s.}]{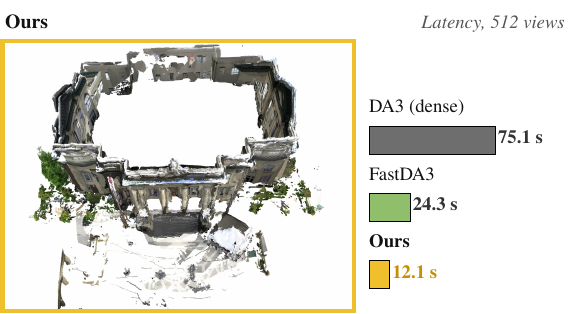}\end{minipage}
\captionsetup{hypcap=false}
\captionof{figure}{\textbf{\ours sets a new Pareto front of speed and accuracy for 3D reconstruction.} Left, \vggto~\cite{wang2026vggto} pose accuracy and speedup over dense attention on 500-view sequences of TUM-dynamics~\cite{sturm2012benchmark} at $512{\times}384$. Each red point is our method at one key budget from 2 to 40\%, and the other markers are prior sparse methods~\cite{deng2026saf3r,shen2025fastvggt,sun2025avggt,wang2025faster} applied to \vggto. Right, our reconstruction of Courthouse from Tanks and Temples~\cite{knapitsch2017tanks}, and DA3~\cite{lin2025depth} latency at 512 views with dense attention, FastVGGT~\cite{shen2025fastvggt} on DA3 (FastDA3) and ours. }
\captionsetup{hypcap=true}
\label{fig:pareto}
\end{center}
\vspace{0.2em}
}]
\begin{abstract}
 Geometric foundation models predict cameras and dense geometry for hundreds of views, but the cost of their global attention grows quadratically with the number of views. In this work, we analyze global attention and find that attention patterns are query-specific for geometric foundation models: each query attends to its own few top keys, the keys with the highest attention weights for that query. Methods that choose keys by a fixed pattern, such as a grid, do not target each query's top keys. Our analysis reveals that the top keys are important, play different roles in each head, and are shared by similar queries. Guided by these findings, we propose \ours, a training-free method that clusters similar queries and lets each query attend to the top keys of its cluster. On Depth Anything 3 (DA3) and \vggto, \ours achieves state-of-the-art or competitive accuracy among prior training-free sparse methods when each query attends to 25\%, 10\% or 5\% of the keys. At 5\%, it gives up to a 7.0$\times$ speedup over dense attention at 512 views and 1.6$\times$ over the fastest prior training-free sparse method. Our findings on multi-view attention point to the potential of top-key selection for extreme sparsity and speedup.
\end{abstract}

\section{Introduction}
\label{sec:intro}
Geometric foundation models recover cameras and dense geometry for a whole image collection in one forward pass~\cite{wang2025vggt,wang2025pi,lin2025depth,keetha2025mapanything,wang2026vggto}, and can be applied to long image sequences. Their global attention layers~\cite{vaswani2017attention} let every token of every view attend to every other, so even with FlashAttention~\cite{dao2022flashattention,dao2024flashattention2,shah2024flashattention3} their cost grows quadratically with the number of views and dominates long-context inference.

Recent training-free methods reduce this cost by letting each query attend to fewer keys~\cite{shen2025fastvggt,wang2025faster,sun2025avggt,deng2026saf3r}. We call the fraction of keys each query attends to the \emph{key budget}. AVGGT~\cite{sun2025avggt} keeps one patch in each $2{\times}2$ window of every view, a 25\% budget. SAF3R~\cite{deng2026saf3r} calibrates a sparse pattern for each attention head, and its latency is dominated by heads that keep a quarter of the keys. Both enforce a fixed structure on the keys. This structure is chosen without looking at each query, so all queries of a head attend to the same keys. We call such methods \emph{sampling} methods.

\begin{figure}[t]
  \centering
  \includegraphics[width=\columnwidth,alt={Bar chart of retained attention mass on 7-Scenes chess for ASAP-3R at 25, 10 and 5 percent budgets, AVGGT, SAF3R and oracle top-key selection at 25 percent. The fixed-structure sampling methods retain less mass than oracle selection.}]{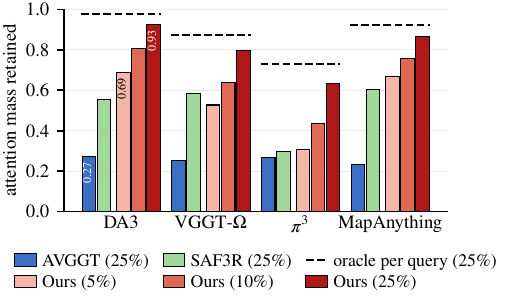}
  \caption{\textbf{Sampling the keys with a fixed structure retains significantly less mass than oracle selection of each query's own top keys.} Attention mass retained for various sparse methods on 7-Scenes \emph{chess}, averaged over attention heads and global layers. Ours 25\%, 10\% and 5\% attend to 25\%, 10\% and 5\% of the keys, and AVGGT, SAF3R and the oracle to 25\%.}
  \label{fig:mass}
\end{figure}

This paper presents \ours (Adaptive Sparse Attention Patterns for 3D Reconstruction), a training-free sparse global attention whose sparsity adapts to the queries. To find which keys a sparse global layer must keep, we first analyze the global attention of four geometric foundation models. We define a query's \emph{attention mass} as the share of its dense softmax weight that falls on the keys it attends to, and its \emph{top keys} as the keys with the highest dense attention weights. On average, a query's top 25\% of keys hold 73 to 98\% of its mass, while AVGGT at the same budget keeps only 23 to 27\% (\cref{fig:mass}). We then study the patterns of these top keys and what they represent in multi-view attention. We believe sampling methods are limited by missing these top keys, as the attention mass they retain is significantly lower. We further leverage three observations about the top keys for efficient selection: similar queries share most of their top keys, top keys are scattered across views rather than concentrated in blocks or windows, and each attention head selects a distinct set of top keys.

Ranking every key for every query costs as much as dense attention, but similar queries share most of their top keys. As such, \ours clusters the queries of each global layer with $k$-means~\cite{vyas2020fast,roy2021efficient} and uses each cluster's centroid, the mean of its queries, to rank the keys. With a fixed number of clusters, the cost of this ranking grows only linearly with the number of tokens. As the top keys are scattered, \ours selects them as individual keys anywhere across the views, with no fixed structure such as blocks or windows. Each query then attends, with its own query vector, to the keys selected for its cluster and to a shared set of evenly spaced keys from every view.

On Depth Anything 3 (DA3)~\cite{lin2025depth} and \vggto~\cite{wang2026vggto}, \ours achieves state-of-the-art or competitive accuracy among prior training-free sparse methods even when each query attends to only 5\% of the keys. At 512 views it gives up to a 7.0$\times$ end-to-end speedup over the dense model, including the time to cluster the queries and select the keys, and a 1.6$\times$ speedup over the fastest prior sparse method. Across key budgets it sets a new Pareto front of speed and accuracy (\cref{fig:pareto}). Fast, training-free selection of each query's top keys, built on these properties of multi-view attention, thus accelerates long-context 3D reconstruction with little loss in accuracy.

Our contributions are as follows: \begin{itemize}[leftmargin=*,itemsep=1pt,topsep=2pt]
\item We analyze multi-view global attention and show that its sparsity pattern depends on the query. Each query attends to a few top keys of its own, which the fixed key structures of existing sparse methods miss. We further provide insight into the meaning of these top keys and their properties in the context of geometric foundation models.

\item Building on this analysis, we propose \ours, which ranks the keys once per cluster of similar queries and selects them as individual keys, with no fixed structure. \ours is a training-free drop-in replacement for global attention in DA3 and \vggto.

\item \ours achieves state-of-the-art or competitive accuracy among prior training-free sparse methods on DA3 and \vggto from 25\% down to 5\% of the keys. At 512 views it gives up to a 7.0$\times$ speedup over the dense model and a 1.6$\times$ speedup over the fastest prior sparse method.
\end{itemize}

\begin{figure*}[t]
  \centering
  \includegraphics[width=0.85\textwidth,alt={Views of 7-Scenes chess with the top-5 percent keys of two similar queries. Yellow patches are keys selected by both queries and pink patches keys selected by only one; the shared keys spread across multiple views.}]{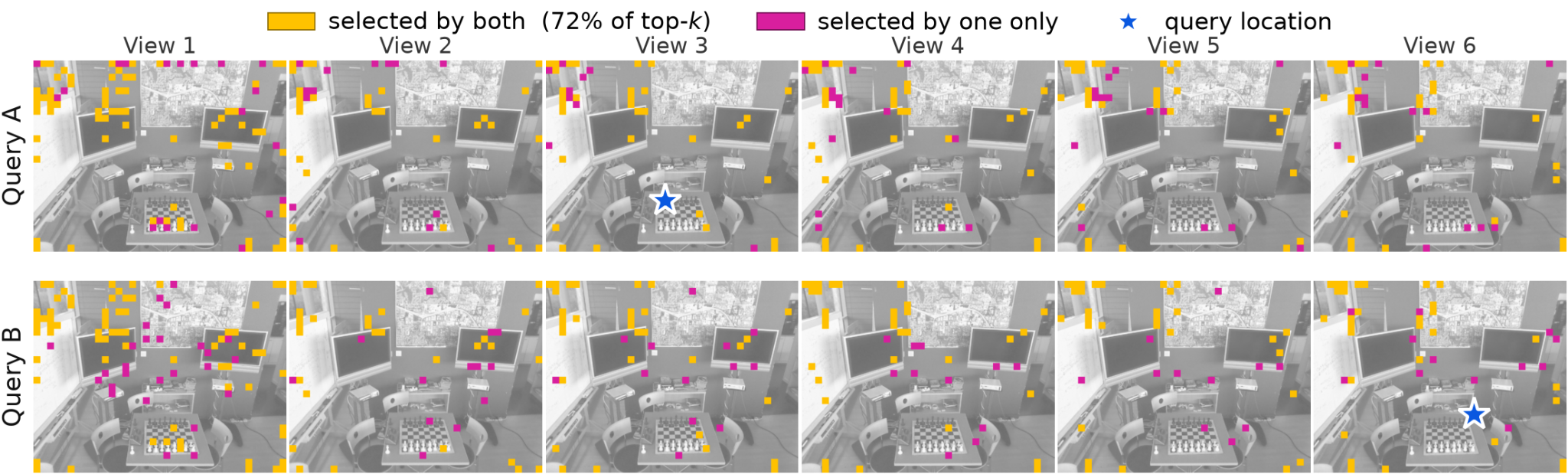}
  \caption{\textbf{Similar queries share many top keys, which are distributed across multiple views.} We visualize the top-5\% keys of each of two queries with similar representations (MapAnything, second global layer, head 21, 7-Scenes \emph{chess}). Yellow patches mark keys selected by both queries, and pink patches mark keys selected by only one. The two queries share 72\% of their top-5\% keys.}
  \label{fig:obs}
\end{figure*}

\section{Related Work}
\label{sec:related}
\paragraph{Feed-forward reconstruction.} Classical pipelines recover cameras with structure-from-motion~\cite{schoenberger2016sfm,pan2024glomap} and dense geometry with multi-view stereo~\cite{schoenberger2016mvs,yao2018mvsnet}, with several optimization stages per scene. Feed-forward reconstruction replaces them, first for image pairs with DUSt3R~\cite{wang2024dust3r} and MASt3R~\cite{anon2024grounding}, which regress point maps directly, and then for many views~\cite{wang2025reconstruction,tang2025dust3r,yang2025fast3r,elflein2025light3r,anon2025continuous}. VGGT~\cite{wang2025vggt}, which grew out of VGGSfM~\cite{wang2024vggsfm}, and its successors~\cite{wang2025pi,lin2025depth,keetha2025mapanything,wang2026vggto} encode each view with a pretrained ViT~\cite{dosovitskiy2021image}, such as DINOv2~\cite{oquab2024dinov2}, and alternate frame-wise attention with global attention over all tokens of all views. Streaming variants~\cite{zhuo2026streamvggt} replace global attention with causal attention over cached past frames, which changes the model and its outputs. \ours keeps global attention over all views and the model's weights, and accelerates attention itself.

\paragraph{Accelerating geometric foundation models.} Most existing sparse methods for these models enforce a fixed structure on the keys. Token merging methods~\cite{shen2025fastvggt,chen2025confidence,shu2025litevggt,wang2025httm} such as FastVGGT~\cite{shen2025fastvggt} reduce the set of KV tokens globally, so every query attends to the same reduced set of tokens. AVGGT~\cite{sun2025avggt} turns early global layers into frame attention and subsamples the keys of the rest on a grid. SparseVGGT~\cite{wang2025faster} and HeSS~\cite{kim2026hess} select whole contiguous blocks of tokens from pooled attention scores, with HeSS calibrating per-head budgets offline. SAF3R~\cite{deng2026saf3r} calibrates a sparse pattern per head offline, with latency dominated by heads that keep a quarter of the keys. FlashVGGT~\cite{wang2025flashvggt} and Speed3R~\cite{ren2026speed3r} retrain the model to attend to compressed descriptors or a selected subset of tokens. \ours instead selects individual top keys for each cluster of similar queries. It needs no retraining or calibration data.

\paragraph{Efficient attention.} Efficient attention has a long history in language and video transformers, through low-rank and kernel approximations of the softmax~\cite{wang2020linformer,choromanski2021performer}, fixed sparse patterns~\cite{child2019generating,beltagy2020longformer,zaheer2020bigbird} and hashing or clustering of queries and keys~\cite{kitaev2020reformer,vyas2020fast,roy2021efficient,daras2020smyrf}. For long contexts, methods such as Quest~\cite{tang2024quest} and NSA~\cite{yuan2025native} select pages or blocks of an ordered sequence~\cite{jiang2024minference,lai2025flexprefill,xu2025xattention,lu2025moba}. Video generation methods such as Sparse VideoGen~\cite{xi2025svg} and SpargeAttn~\cite{zhang2025spargeattn} group tokens into blocks~\cite{zhang2025sta,losa} or $k$-means clusters~\cite{yang2025svg2}. Block methods rely on token locality, which multi-view top keys often lack. AdaCluster~\cite{adacluster} clusters queries and keys separately in each attention head and lets each query cluster attend to whole key clusters. \ours instead selects individual keys. DeepSeek Sparse Attention~\cite{deepseekai2025deepseek} selects individual tokens for each query, but with a trained indexer.

\section{Analyzing Global Attention}
\label{sec:analysis}
We analyze the global attention of four geometric foundation models, DA3~\cite{lin2025depth}, \vggto~\cite{wang2026vggto}, \pithree~\cite{wang2025pi} and MapAnything~\cite{keetha2025mapanything}, computed from each model's queries and keys. We measure the attention mass each query retains under a sparse key set (\cref{sec:intro}), averaged over attention heads and global layers. Four properties motivate our design.

\begin{figure*}[t]
  \centering
  \includegraphics[width=\textwidth,alt={Left, four views of ETH3D facade with the top-5 percent keys of one query in three heads of DA3's eleventh global layer: one head finds the query's match in other views, one spreads over all views, one attends only to the reference view. Right, a grid giving the type of every head in every global layer of DA3.}]{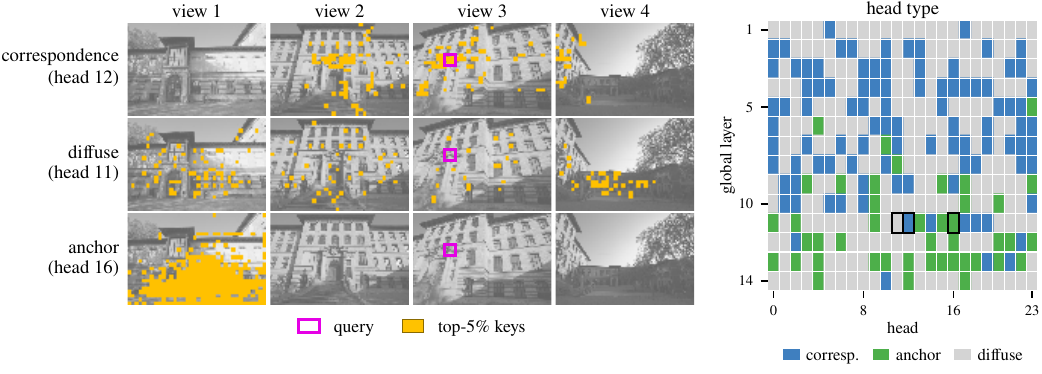}
  \caption{\textbf{Different heads select different top keys for the same query.} Left, top-5\% keys (yellow) of one query (magenta) in three heads of the eleventh global layer of DA3 on ETH3D \emph{facade}, in four of its views. Head 12 finds the query's match in the other views, head 11 spreads evenly over all views, and head 16 attends only to the reference view (view 1). Right, type of every head in every global layer of DA3, with the three heads on the left outlined. Heads are indexed from 0.}
  \label{fig:heads}
\end{figure*}

\paragraph{Observation 1: attention mass is concentrated in each query's top keys.}
AVGGT~\cite{sun2025avggt} views global attention as alignment, for which a few evenly spread anchors suffice, and keeps a uniform grid of keys. We hypothesize instead that each query concentrates its attention on its \emph{own} subset of keys, which an evenly spread key set mostly misses. For each query, an oracle keeps only its top keys at a given budget, the keys with the highest dense attention weights. At a 25\% budget, on all four models, these top keys hold on average 73 to 98\% of a query's attention mass (\cref{fig:mass}). Sampling methods such as AVGGT and SAF3R enforce a fixed key structure and, at the same 25\% budget, retain far less of this mass than the oracle. The predictions also depend on these keys. \Cref{sec:keysets} shows how removing the top keys collapses DA3 and analyzes them further. We believe that prior methods do not target these top keys, which limits their performance.

\paragraph{Observation 2: similar queries share their top keys.}
We observe that similar queries share most of their top keys. \Cref{fig:obs} shows a representative pair of queries, the median-overlap pair of one $k$-means cluster. The two queries share 72\% of their top-5\% keys. This overlap suggests that similar queries can share one selection of top keys.

\paragraph{Observation 3: the top keys are scattered, not grouped.}
The top keys in \cref{fig:obs} are often individual patches spread over every view rather than single contiguous regions. In heads 12 and 11 of \cref{fig:heads}, many top keys do not neighbor each other. Sparse attention methods that select keys in blocks or groups~\cite{wang2025faster,kim2026hess,zhang2025spargeattn} assume that top keys are spatially contiguous in the image plane, which often does not hold. Grouping keys by feature similarity with $k$-means~\cite{yang2025svg2,adacluster} also appears to miss top keys (see the ablation in \cref{tab:kclust}). The scattered top keys suggest selecting them individually rather than in blocks or groups.

\paragraph{Observation 4: each head selects its own top keys.}
Each head has its own queries and keys, so the same token can need different keys in each head (\cref{fig:heads}). We observe three recurring types among the global heads of DA3. Correspondence heads attend strongly to the query's matches in the other views, much like feature matching in structure-from-motion, which suggests that they keep the same point consistent across views. Anchor heads attend mostly to the reference view and likely relate every view to the reference frame in which DA3 expresses its predictions. Diffuse heads spread their attention thinly over all views and may gather scene-level context. We assign the types with a simple rule. A head is an anchor head if at least half of its top 1\% keys lie in the reference view, and a correspondence head if its top keys land within one patch of the query's 3D point in at least half of the other views that see it. All other heads are diffuse heads. Correspondence heads are frequent in the early and middle global layers, while anchor heads appear mostly in the later layers (\cref{fig:heads}, right). SAF3R~\cite{deng2026saf3r} also finds head-specific patterns and calibrates one for each head offline. We use the head types only for analysis. The top keys change with both the head and the query, so we select them separately for every head without calibration. The Supplementary Materials give more details, and \cref{sec:keysets} analyzes the role of the top keys in each head type.
\section{Method}
\label{sec:method}
\begin{figure*}[t]
  \centering
  \includegraphics[width=\textwidth,alt={Method diagram: queries of a global attention layer are clustered with k-means; each cluster attends to its own top keys plus coverage keys shared by all clusters, and the key budget is split between the two.}]{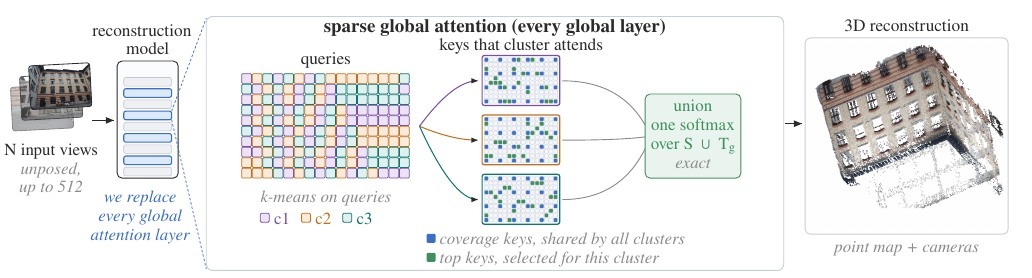}
  \caption{\textbf{Each query cluster attends to its own top keys plus a shared set of coverage keys.} For each global attention layer, we cluster the queries with $k$-means and find the top keys of each query cluster. All queries of a cluster attend to its top keys plus coverage keys shared by all clusters. The key budget is split between top keys and coverage keys.}
  \label{fig:method}
\end{figure*}
Following Observation~1 (\cref{sec:analysis}), \ours approximates the top keys of each query. It replaces every global attention layer of a frozen geometric foundation model with sparse attention, in which each query attends to the top keys selected for its cluster plus a shared set of evenly spaced coverage keys (\cref{fig:method}). Frame-wise attention, all weights and the prediction heads stay unchanged, so the same operator applies to DA3 and \vggto without retraining or calibration.

\subsection{Preliminaries}
Geometric foundation models alternate frame-wise attention within each view with global attention over all views. A global attention layer receives the tokens of all views at once, $N$ tokens in total. Each of its $H$ heads projects them to queries $Q=[q_1,\dots,q_N]^\top$, keys $K=[k_1,\dots,k_N]^\top$ and values $V=[v_1,\dots,v_N]^\top$ in $\mathbb{R}^{N\times D}$, where $D$ is the head dimension. Dense attention computes, for every query $q_i$,
\begin{equation}
  o_i = \operatorname{softmax}\!\big(q_i K^\top/\sqrt{D}\big)\,V,
  \label{eq:dense}
\end{equation}
so its cost grows with $N^2$. At key budget $b$ each query attends to $bN$ keys. A share $f$ of the budget goes to the set $\Tset_g$ of keys selected for each query cluster $g$, and the rest to a set $\Sset$ of coverage keys shared by all queries. We fix $f{=}50\%$.

\subsection{Query Clustering}
Finding the top keys of every query separately would mean scoring every key against every query, which costs as much as dense attention itself. Similar queries share most of their top keys (Observation~2), so \ours groups similar queries into clusters and finds the top keys once per cluster, similar to clustered attention~\cite{vyas2020fast}. Two iterations ($m{=}2$) of $k$-means, initialized from random queries, partition the $N$ queries into $G{=}128$ clusters $C_1,\dots,C_{G}$. The $k$-means runs on each token's queries concatenated across all heads, so all heads share the same clusters. In each head, cluster $C_g$ is represented by its centroid, the mean of its queries,
\begin{equation}
  c_g = \frac{1}{|C_g|}\sum_{i\in C_g} q_i .
  \label{eq:centroid}
\end{equation}
The clustering is recomputed for every input and layer, so the selected keys adapt to each scene and layer instead of following a pattern fixed or calibrated before inference.

\subsection{Coverage Keys}
\label{sec:coverage}
Every query attends to the coverage set $\Sset$ of $(1{-}f)bN$ keys, made of the same number of patches from every view, evenly spaced on each view's patch grid. Selection keeps each query's few top keys but drops its many non-top keys, its tail, which together still contribute to the output. For a query $q_i$ in cluster $C_g$, we aim to estimate this tail contribution, $\sum_{j\notin\Tset_g} e^{q_i k_j^\top/\sqrt{D}}\,v_j$, through coverage keys, an evenly spaced sample of these non-top keys. In the softmax, however, a coverage key carries only its own weight. We therefore add $\log\beta$ to its score, where $\beta = (N-fbN)/\big((1{-}f)bN\big)$ is the number of non-top keys per coverage key, and call these weighted coverage keys. See the Supplementary Materials for an analysis of how coverage keys estimate the mass of the non-top keys.

\subsection{Key Selection and Attention}
Each query's top keys hold most of its attention mass (Observation~1), so each cluster selects the top keys of its queries. In each head (Observation~4), the cluster's centroid scores every key, $s_g = c_g K^\top$, and the cluster keeps the indices of the $fbN$ highest scores outside $\Sset$ as its selected set $\Tset_g$. As the centroid is the mean query, $s_g$ ranks keys by the members' mean logit. Selection is per key rather than per block, window or merged token, as the top keys are scattered individually rather than grouped (Observation~3).

Every query $q_i$ with $i\in C_g$ attends to the coverage keys and its cluster's selected keys in a single softmax,
\begin{equation}
  o_i = \operatorname{softmax}\!\big(q_i K_{\Sset\cup\Tset_g}^\top/\sqrt{D} + \mu\big)\,V_{\Sset\cup\Tset_g},
  \label{eq:ours}
\end{equation}
which replaces \cref{eq:dense}. The offset $\mu$ adds $\log\beta$ to the scores of the coverage keys (\cref{sec:coverage}) and $0$ to those of the selected keys. Each query attends to $bN$ keys with its own query vector. We evaluate \cref{eq:ours} as two attention calls, one over $\Sset$ shared by all queries and one over $\Tset_g$, and combine their outputs $o_\Sset, o_{\Tset_g}$ exactly through the log-sum-exp $\lambda_\Sset, \lambda_{\Tset_g}$ of their scores, including $\mu$,
\begin{equation}
  o_i = \frac{e^{\lambda_\Sset}\,o_\Sset + e^{\lambda_{\Tset_g}}\,o_{\Tset_g}}{e^{\lambda_\Sset} + e^{\lambda_{\Tset_g}}}.
  \label{eq:merge}
\end{equation}

\subsection{Cost}
Dense attention costs $4HN^2D$ FLOPs, and \ours costs
\begin{equation}
  4bHN^2D \;+\; 2(m{+}1)\,H G N D \;+\; H G N.
  \label{eq:cost}
\end{equation}
The three terms are attention over the budget, $m$ iterations of $k$-means with centroid scoring, and top-$k$. The overhead grows linearly with $N$, while attention grows with $N^2$. As the number of views grows, the overhead becomes small, and a global layer needs about a fraction $b$ of the FLOPs of dense attention.

\section{Experiments}
\label{sec:exp}
\begin{figure*}[t]
  \centering
  \includegraphics[width=0.97\textwidth,alt={Line plots of speedup over dense attention against sequence length on 7-Scenes chess for DA3 and VGGT-Omega at several budgets; at a 5 percent budget and 512 views ASAP-3R reaches 1.6 times the speedup of the fastest prior sparse method.}]{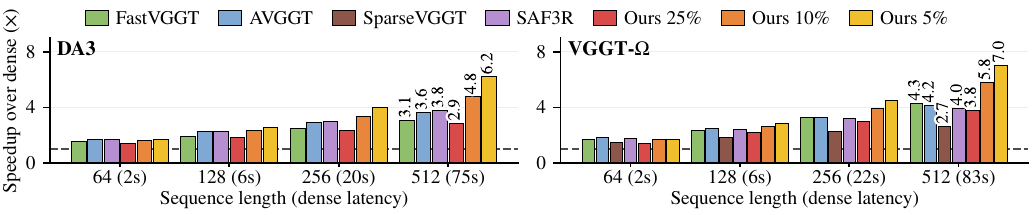}
  \caption{\textbf{As the budget shrinks to 5\%, our method reaches 1.6$\times$ the speedup of the fastest prior sparse method at 512 views.} Speedup over dense attention at various sequence lengths on 7-Scenes \emph{chess}, with $504{\times}378$ inputs for DA3 and $592{\times}448$ for \vggto.}
  \label{fig:efficiency}
\end{figure*}

\begin{table*}[t]
\centering\renewcommand{\arraystretch}{0.85}
\caption{\textbf{Even at a 5\% key budget, our method is comparable to the state of the art across multiple models.} Pose AUC (\%) and reconstruction Chamfer distance (CD) and F1, with 10 to 128 input views per scene. At 5\%, \ours still leads every prior sparse method on Co3D-v2 with both backbones and on ETH3D AUC@3 with \vggto. Cell colors mark the {\setlength{\fboxsep}{1pt}\colorbox{red!25}{first}, \colorbox{orange!25}{second} and \colorbox{yellow!30}{third}} best sparse method.}
\label{tab:ours cmp sparse pose}
\scriptsize\setlength{\tabcolsep}{2.3pt}
\begin{tabular}{@{}l*{20}{c}@{}}
\toprule
\textbf{Method} &
\multicolumn{2}{c}{\textbf{Co3D-v2}~\cite{reizenstein2021common}} &
\multicolumn{4}{c}{\textbf{7-Scenes}~\cite{shotton2013scene}} &
\multicolumn{4}{c}{\textbf{ETH3D}~\cite{schops2017multi}} &
\multicolumn{4}{c}{\textbf{ScanNet++}~\cite{yeshwanth2023scannet}} &
\multicolumn{4}{c}{\textbf{HiRoom}~\cite{lin2025depth}} &
\multicolumn{2}{c}{\textbf{DTU}~\cite{aanaes2016large}} \\
\cmidrule(lr){2-3} \cmidrule(lr){4-7} \cmidrule(lr){8-11} \cmidrule(lr){12-15} \cmidrule(lr){16-19} \cmidrule(lr){20-21}
 & \begin{tabular}[b]{@{}c@{}}AUC\\@30$^\uparrow$\end{tabular} & \begin{tabular}[b]{@{}c@{}}AUC\\@3$^\uparrow$\end{tabular} & \begin{tabular}[b]{@{}c@{}}AUC\\@30$^\uparrow$\end{tabular} & \begin{tabular}[b]{@{}c@{}}AUC\\@3$^\uparrow$\end{tabular} & CD$^\downarrow$ & F1$^\uparrow$ & \begin{tabular}[b]{@{}c@{}}AUC\\@30$^\uparrow$\end{tabular} & \begin{tabular}[b]{@{}c@{}}AUC\\@3$^\uparrow$\end{tabular} & CD$^\downarrow$ & F1$^\uparrow$ & \begin{tabular}[b]{@{}c@{}}AUC\\@30$^\uparrow$\end{tabular} & \begin{tabular}[b]{@{}c@{}}AUC\\@3$^\uparrow$\end{tabular} & CD$^\downarrow$ & F1$^\uparrow$ & \begin{tabular}[b]{@{}c@{}}AUC\\@30$^\uparrow$\end{tabular} & \begin{tabular}[b]{@{}c@{}}AUC\\@3$^\uparrow$\end{tabular} & CD$^\downarrow$ & F1$^\uparrow$ & \begin{tabular}[b]{@{}c@{}}AUC\\@30$^\uparrow$\end{tabular} & \begin{tabular}[b]{@{}c@{}}AUC\\@3$^\uparrow$\end{tabular} \\
\midrule
\rowcolor{gray!10} DA3~\cite{lin2025depth} & 90.58 & 53.28 & 86.71 & 28.59 & 0.124 & 0.524 & 91.40 & 48.37 & 0.452 & 0.793 & 98.17 & 84.85 & 0.057 & 0.796 & 95.92 & 80.20 & 0.046 & 0.859 & 99.38 & 93.99 \\
FastDA3~\cite{shen2025fastvggt} & 87.31 & 43.42 & 85.90 & 28.53 & 0.134 & \rktwo{0.529} & 88.53 & 37.89 & 0.501 & 0.734 & 94.58 & 76.36 & \rkone{0.058} & \rkthree{0.782} & 92.93 & 63.23 & 0.060 & 0.762 & 98.82 & 88.69 \\
ADA3~\cite{sun2025avggt} & 84.44 & 39.72 & 85.15 & 25.05 & \rktwo{0.132} & \rkone{0.533} & 64.13 & 16.60 & 1.260 & 0.420 & 71.26 & 30.84 & 0.182 & 0.467 & 85.36 & 49.32 & 0.130 & 0.631 & 97.36 & 77.91 \\
SAF3R-DA3~\cite{deng2026saf3r} & 89.73 & 50.42 & \rkthree{86.80} & \rkthree{28.84} & 0.134 & 0.514 & 87.85 & 35.39 & 0.474 & 0.710 & 92.84 & 62.79 & 0.074 & 0.673 & 94.68 & \rkthree{79.15} & 0.051 & 0.842 & 98.99 & 90.39 \\
\ifshowhess HeSS-DA3~\cite{kim2026hess} & 90.28 & 47.98 & \rkone{86.90} & 28.72 & \rktwo{0.132} & \rkthree{0.522} & \rktwo{90.64} & \rktwo{44.61} & 0.504 & 0.717 & 97.71 & 81.07 & 0.061 & 0.768 & 94.46 & 68.32 & 0.058 & 0.743 & 97.91 & 80.70 \\ \fi
\textbf{\ours}-DA3 (25\%) & \rkone{91.20} & \rkone{53.06} & \rktwo{86.81} & \rkone{29.17} & \rkone{0.131} & 0.509 & \rkone{91.32} & \rkone{48.87} & \rkthree{0.472} & \rktwo{0.749} & \rkone{98.14} & \rkone{84.51} & \rktwo{0.059} & \rkone{0.783} & \rkone{95.79} & \rkone{79.91} & \rkone{0.049} & \rktwo{0.855} & \rkone{99.39} & \rkone{94.12} \\
\textbf{\ours}-DA3 (10\%) & \rktwo{91.03} & \rktwo{52.67} & 86.77 & \rktwo{28.96} & 0.133 & 0.517 & \rkthree{90.22} & \rkthree{44.11} & \rktwo{0.466} & \rkthree{0.744} & \rktwo{98.08} & \rktwo{83.97} & \rktwo{0.059} & \rkone{0.783} & \rktwo{95.59} & \rktwo{79.56} & \rkone{0.049} & \rkone{0.860} & \rktwo{99.31} & \rktwo{93.23} \\
\textbf{\ours}-DA3 (5\%) & \rkthree{90.97} & \rkthree{52.47} & 86.73 & 28.59 & 0.135 & 0.500 & 89.20 & 39.54 & \rkone{0.462} & \rkone{0.755} & \rkthree{98.04} & \rkthree{83.38} & \rktwo{0.059} & 0.781 & \rkthree{95.21} & 78.13 & \rkthree{0.050} & \rkthree{0.854} & \rkthree{99.15} & \rkthree{91.73} \\
\midrule
\rowcolor{gray!10} VGGT-$\Omega$~\cite{wang2026vggto} & 90.83 & 55.15 & 94.40 & 59.93 & 0.097 & 0.594 & 91.34 & 39.96 & 0.464 & 0.751 & 97.36 & 76.71 & 0.086 & 0.659 & 98.24 & 84.63 & 0.021 & 0.924 & 85.78 & 60.73 \\
Fast-$\Omega$~\cite{shen2025fastvggt} & 87.99 & 40.68 & \rkone{93.91} & \rkone{56.63} & 0.094 & \rkone{0.596} & \rkthree{90.29} & 34.98 & \rkthree{0.479} & \rkone{0.758} & 96.40 & 69.39 & 0.080 & 0.666 & 95.64 & 67.49 & \rkthree{0.032} & \rkthree{0.836} & 83.71 & \rkone{64.42} \\
A-$\Omega$~\cite{sun2025avggt} & 87.09 & 35.30 & 93.74 & \rktwo{55.25} & 0.098 & 0.581 & 89.42 & 34.41 & 0.528 & 0.690 & 96.15 & 67.52 & 0.087 & 0.660 & 94.91 & 64.14 & 0.037 & 0.803 & 83.56 & \rkthree{63.04} \\
SAF3R-$\Omega$~\cite{deng2026saf3r} & 87.91 & 38.15 & 93.80 & 54.83 & \rkone{0.090} & \rkthree{0.591} & 89.67 & 33.99 & 0.505 & 0.717 & \rkthree{96.59} & \rkthree{70.72} & 0.081 & 0.666 & 95.99 & 69.90 & 0.037 & 0.828 & 84.28 & \rktwo{63.09} \\
Sparse-$\Omega$~\cite{wang2025faster} & 87.34 & 36.65 & 92.81 & 49.48 & 0.094 & 0.563 & 88.27 & 25.04 & 0.500 & 0.700 & 96.16 & 66.86 & 0.080 & 0.670 & 95.25 & 63.79 & 0.056 & 0.620 & 84.26 & 59.23 \\
\textbf{\ours}-$\Omega$ (25\%) & \rkone{90.57} & \rkone{53.60} & \rkthree{93.85} & 54.86 & \rkone{0.090} & 0.586 & \rkone{91.02} & \rkone{39.41} & \rkthree{0.479} & \rkthree{0.750} & \rkone{97.25} & \rkone{75.68} & \rkthree{0.075} & \rktwo{0.698} & \rkone{98.24} & \rkone{84.75} & \rkone{0.023} & \rkone{0.910} & \rkone{86.08} & 59.14 \\
\textbf{\ours}-$\Omega$ (10\%) & \rktwo{90.09} & \rktwo{51.44} & 93.80 & 54.43 & \rkthree{0.091} & 0.586 & \rktwo{90.64} & \rkthree{39.07} & \rktwo{0.473} & 0.740 & \rktwo{96.94} & \rktwo{72.90} & \rktwo{0.074} & \rkone{0.702} & \rktwo{97.92} & \rktwo{81.59} & \rktwo{0.029} & \rktwo{0.872} & \rktwo{85.87} & 59.51 \\
\textbf{\ours}-$\Omega$ (5\%) & \rkthree{89.51} & \rkthree{47.13} & \rktwo{93.86} & \rkthree{54.94} & \rkthree{0.091} & \rktwo{0.592} & 90.14 & \rktwo{39.37} & \rkone{0.466} & \rktwo{0.751} & 96.50 & 69.04 & \rkone{0.073} & \rkthree{0.695} & \rkthree{97.17} & \rkthree{75.95} & 0.036 & 0.798 & \rkthree{85.28} & 59.35 \\
\bottomrule
\end{tabular}
\end{table*}

\begin{table}[t]
\centering\renewcommand{\arraystretch}{0.85}
\caption{\textbf{Our method at a 5\% budget on DA3 matches or outperforms prior sparse methods on pose while being much faster than dense attention.} Pose and reconstruction on ScanNet-50 at 500 views, on one H100 GPU, with images resized to 504 pixels (long side) for DA3 and 518 pixels wide for \vggto. ATE and RPE-T are in meters, ARE and RPE-R in degrees.}
\label{tab:ours cmp dense}
\setlength{\tabcolsep}{2.5pt}
\resizebox{\columnwidth}{!}{
\begin{tabular}{@{} l *{5}{c} @{}}
\toprule
\textbf{Method}
 & ATE$^\downarrow$ & ARE$^\downarrow$ & RPE-T/R$^\downarrow$ & CD$^\downarrow$ & Spd.$^\uparrow$ \\
\midrule
\rowcolor{gray!10} DA3~\cite{lin2025depth} & 0.13 & 3.73 & 0.02/0.77 & 0.40 & 1.0$\times$ \\
FastDA3~\cite{shen2025fastvggt} & 0.13 & 3.94 & 0.02/1.00 & 0.40 & 3.1$\times$ \\
ADA3~\cite{sun2025avggt} & 0.43 & 13.42 & 0.10/7.67 & 0.45 & 3.8$\times$ \\
SAF3R-DA3~\cite{deng2026saf3r} & 0.16 & 5.71 & 0.04/1.89 & 0.43 & 3.8$\times$ \\
\ifshowhess HeSS-DA3~\cite{kim2026hess} & OOM & OOM & OOM & OOM & OOM \\ \fi
\textbf{\ours}-DA3 (25\%) & 0.13 & 3.76 & 0.02/0.83 & 0.41 & 3.0$\times$ \\
\textbf{\ours}-DA3 (10\%) & 0.13 & 3.79 & 0.02/0.95 & 0.41 & 5.0$\times$ \\
\textbf{\ours}-DA3 (5\%) & 0.13 & 3.75 & 0.02/0.82 & 0.41 & 6.3$\times$ \\
\midrule
\rowcolor{gray!10} VGGT-$\Omega$~\cite{wang2026vggto} & 0.13 & 3.69 & 0.02/0.53 & 0.56 & 1.0$\times$ \\
Fast-$\Omega$~\cite{shen2025fastvggt} & 0.13 & 3.62 & 0.02/0.53 & 0.56 & 3.3$\times$ \\
A-$\Omega$~\cite{sun2025avggt} & 0.16 & 4.43 & 0.04/0.85 & 0.54 & 4.1$\times$ \\
SAF3R-$\Omega$~\cite{deng2026saf3r} & 0.13 & 3.70 & 0.02/0.55 & 0.54 & 3.8$\times$ \\
Sparse-$\Omega$~\cite{wang2025faster} & 0.15 & 4.00 & 0.02/0.59 & 0.55 & 2.6$\times$ \\
\textbf{\ours}-$\Omega$ (25\%) & 0.13 & 3.70 & 0.02/0.53 & 0.55 & 3.7$\times$ \\
\textbf{\ours}-$\Omega$ (10\%) & 0.13 & 3.70 & 0.02/0.53 & 0.55 & 5.6$\times$ \\
\textbf{\ours}-$\Omega$ (5\%) & 0.14 & 3.69 & 0.03/0.57 & 0.56 & 6.8$\times$ \\
\bottomrule
\end{tabular}
}
\end{table}

\subsection{Setup}
\label{sec:setup}
We replace every global attention layer of DA3~\cite{lin2025depth} and \vggto~\cite{wang2026vggto}, keep all weights frozen, and report budgets $b\in\{25,10,5\}\%$.

\paragraph{Benchmarks and metrics.} Sparse-view settings, with few input views, follow the SAF3R protocol~\cite{deng2026saf3r} on the DA3 benchmark, with Co3D-v2~\cite{reizenstein2021common}, 7-Scenes~\cite{shotton2013scene}, ETH3D~\cite{schops2017multi}, ScanNet++~\cite{yeshwanth2023scannet}, HiRoom~\cite{lin2025depth} and DTU~\cite{aanaes2016large} (10 to 128 views). Dense-view settings, with long contexts, use ScanNet-50~\cite{dai2017scannet} at 500 views and, for \vggto, 500-frame TUM-dynamics~\cite{sturm2012benchmark} sequences (\vggto protocol). We measure latency on 7-Scenes \emph{chess} at 64 to 512 views. Following SAF3R, we report the area under the curve (AUC) of the relative pose angular error at 3$^\circ$ and 30$^\circ$, with AUC@3 measuring fine pose, and reconstruction Chamfer distance (CD) and F1. In dense-view settings we report absolute trajectory error (ATE), absolute rotation error (ARE), relative pose errors (RPE-T/R) and CD. Speedups (Spd.) compare the full forward pass of each method with that of the dense model. Reconstruction accuracy and completeness, and ScanNet-50 at 300 and 700 views, are in the Supplementary Materials.

\paragraph{Baselines.} We compare against FastVGGT~\cite{shen2025fastvggt}, AVGGT~\cite{sun2025avggt}, SAF3R~\cite{deng2026saf3r} with its released per-head patterns, and SparseVGGT~\cite{wang2025faster}, named per backbone (FastDA3 and Fast-$\Omega$ for FastVGGT, ADA3 and A-$\Omega$ for AVGGT, Sparse-$\Omega$ for SparseVGGT, SAF3R-DA3 and SAF3R-$\Omega$ for SAF3R). AVGGT and SAF3R use a 25\% key budget. For DA3 we take the baseline numbers reported in the SAF3R paper. For \vggto we transfer each baseline from its released source code to the global attention layers, and re-implement it from the paper where no code is available. On DA3 we also compare against HeSS~\cite{kim2026hess}, using its official code. HeSS calibrates per-head block budgets offline. It runs out of memory at 500 views.

\paragraph{Implementation.} \ours uses $G{=}128$ query clusters, $m{=}2$ $k$-means iterations and an even split $f{=}50\%$ for every backbone and budget. We compute attention over the weighted coverage keys and over each cluster's selected keys with custom Triton~\cite{tillet2019triton} kernels. Latencies listed below use one H100.

\begin{figure*}[t]
  \centering
  \setlength{\unitlength}{0.85\textwidth}%
  \begin{picture}(1,0.3521)
    \put(0.045,0){\includegraphics[width=0.955\unitlength,alt={Two query clusters on ETH3D courtyard and the keys selected for them across views by DA3: window queries (top) select window panes in most views, and paving queries (bottom) select the ground.}]{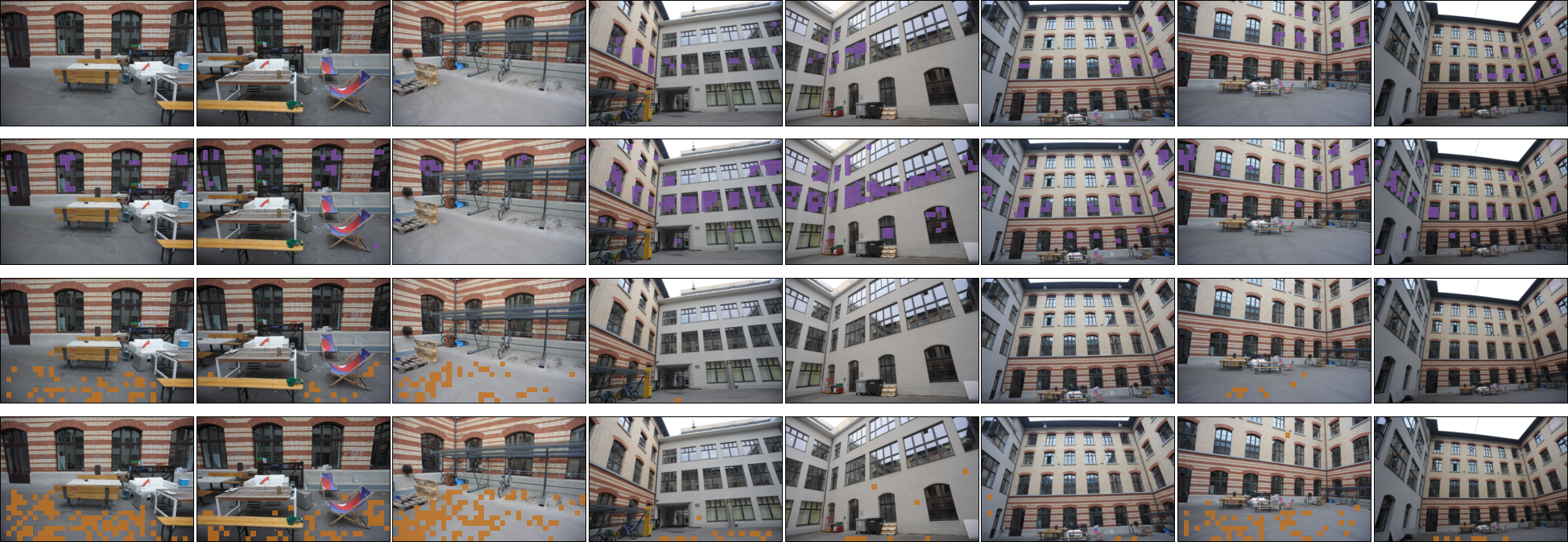}}
    \put(0.1047,0.3361){\makebox(0,0)[b]{\small view 1}}
    \put(0.2241,0.3361){\makebox(0,0)[b]{\small view 2}}
    \put(0.3434,0.3361){\makebox(0,0)[b]{\small view 3}}
    \put(0.4628,0.3361){\makebox(0,0)[b]{\small view 4}}
    \put(0.5822,0.3361){\makebox(0,0)[b]{\small view 5}}
    \put(0.7016,0.3361){\makebox(0,0)[b]{\small view 6}}
    \put(0.8209,0.3361){\makebox(0,0)[b]{\small view 7}}
    \put(0.9403,0.3361){\makebox(0,0)[b]{\small view 8}}
    \put(0.036,0.2888){\rotatebox{90}{\makebox(0,0)[b]{\footnotesize\shortstack{cluster 27\\\textcolor[rgb]{0.48,0.31,0.64}{queries}}}}}
    \put(0.036,0.2063){\rotatebox{90}{\makebox(0,0)[b]{\footnotesize\shortstack{selected\\\textcolor[rgb]{0.48,0.31,0.64}{keys}}}}}
    \put(0.036,0.1238){\rotatebox{90}{\makebox(0,0)[b]{\footnotesize\shortstack{cluster 26\\\textcolor[rgb]{0.76,0.44,0.11}{queries}}}}}
    \put(0.036,0.0413){\rotatebox{90}{\makebox(0,0)[b]{\footnotesize\shortstack{selected\\\textcolor[rgb]{0.76,0.44,0.11}{keys}}}}}
  \end{picture}
  \caption{\textbf{Each query cluster selects a small set of semantically relevant keys across views.} Two query clusters and the keys selected for them by head 9 of the third global layer of DA3 on ETH3D \emph{courtyard} (10\% budget). Window queries (top) select window panes in most views, and paving queries (bottom) select the ground.}
  \label{fig:clusters}
\end{figure*}
\subsection{Sparse-View Settings}
\label{sec:sparse}
Under sparse-view settings, \ours loses less pose accuracy than prior sparse methods on most benchmarks (\cref{tab:ours cmp sparse pose}). HeSS adapts block budgets per head but still keeps whole blocks and falls more than 10 AUC@3 points behind \ours at a 25\% budget on HiRoom and DTU. A fixed structure such as a stride or blocks misses many of each query's top keys, while selection keeps them. Even at a 5\% budget, \ours outperforms every prior sparse method on Co3D-v2 with both DA3 and \vggto.

Reconstruction mostly follows the same pattern (\cref{tab:ours cmp sparse pose}). We believe point maps and camera pose depend on the same top keys, so selecting each query's top keys preserves both. \ours reaches F1 close to dense attention on HiRoom with DA3 and leads every ScanNet++ and HiRoom reconstruction metric among prior training-free sparse methods with \vggto at a 25\% budget.

\subsection{Dense-View Settings}
\label{sec:dense}
With hundreds of views, the smallest budget keeps accuracy close to dense attention at the highest speed (\cref{tab:ours cmp dense}). On ScanNet-50, \ours-DA3 at a 5\% budget matches or outperforms prior training-free sparse methods on every pose metric. It matches the trajectory error of dense attention while running 6.3$\times$ faster. \ours-$\Omega$ at a 5\% budget stays within 0.01 ATE of dense \vggto while running 6.8$\times$ faster, against 4.1$\times$ for the fastest prior sparse method, A-$\Omega$. On TUM-dynamics, \ours-$\Omega$ at a 10\% budget stays close to the pose accuracy of dense \vggto (40.7 against 41.2 AUC@3), and across budgets \ours sets a new Pareto front of speed and accuracy (\cref{fig:pareto}, left).

\begin{figure}[t]
  \centering
  \includegraphics[width=0.8\columnwidth,alt={Two line plots against the number of query clusters on HiRoom at a 10 percent budget with DA3: retained attention mass (left) and AUC@3 (right) both rise with more clusters, with diminishing gains.}]{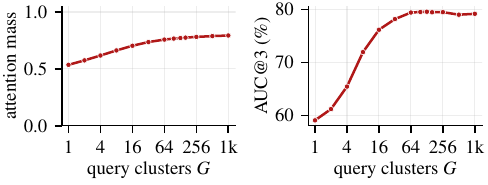}
  \caption{\textbf{Increasing the number of query clusters in our method raises the retained attention mass, but the improvement diminishes.} Retained mass (left) and AUC@3 (right) vs.\ number of clusters (DA3, HiRoom, 10\% budget).}
  \label{fig:qg}
\end{figure}
\subsection{Speed vs.\ Number of Views}
\label{sec:speed}
The speedup of the 5\% budget rises with the context length on both backbones (\cref{fig:efficiency}). With 64 views, global attention takes a smaller share of the runtime, and every sparse method gives a much smaller speedup than at 512 views. As the number of views grows, global attention, quadratic in the number of tokens, dominates the runtime, while the selection overhead grows only linearly, as \cref{eq:cost} shows. Prior sparse methods attend to a quarter of the keys, while \ours at 5\% attends to one key in twenty, so its lead grows with the context length. At 512 views, \ours at 5\% runs 6.2$\times$ faster than dense DA3 and 7.0$\times$ faster than dense \vggto.

\subsection{Ablation Studies}
\label{sec:ablation}
All ablations use DA3 at a 10\% key budget, primarily on the HiRoom dataset from the DA3 benchmark.

\begin{table}[!h]
\centering\renewcommand{\arraystretch}{0.85}
\caption{\textbf{Selection carries most of the accuracy, and weighted coverage keys add to it.} Pose AUC@3 of DA3 on ScanNet++ and HiRoom at a 10\% key budget.}
\label{tab:split}
\setlength{\tabcolsep}{4pt}
\small
\begin{tabular}{@{}lcc@{}}
\toprule
\textbf{Split} & ScanNet++ & HiRoom \\
\midrule
$f{=}0$ (coverage only) & 76.81 & 55.35 \\
$f{=}50\%$, unweighted coverage keys & 80.38 & 76.93 \\
$f{=}50\%$ (\ours) & \textbf{83.97} & \textbf{79.56} \\
$f{=}100\%$ (selection only) & 78.48 & 76.88 \\
\bottomrule
\end{tabular}
\end{table}
\paragraph{Selection and coverage.} We first test whether \ours needs both of its key sets, the top keys selected for each cluster and the evenly spaced coverage keys (\cref{tab:split}). Without selected keys, HiRoom AUC@3 drops by 24.2 points, so selection carries most of the accuracy. Coverage keys still help. On ScanNet++, the even split is 5.5 AUC@3 points above selection only, although it moves budget from selected top keys. Without the $\log\beta$ offset the gain falls to 1.9 points. \Cref{sec:keysets} examines why coverage keys help.

\paragraph{Query clusters.} We next check that clustering groups queries in a meaningful way and examine what each cluster selects. The clusters of \cref{fig:clusters} group queries by content rather than by view. Window queries from several views select keys on window panes in most views, and paving queries select keys on the ground. The selected keys follow the scene, not a fixed grid, stride or block of tokens, and each cluster keeps mostly keys relevant to its queries.

\paragraph{Number of query clusters.} With a single cluster, all queries share one key set, as in sampling, and keep only 0.54 of the attention mass (\cref{fig:qg}). Each added cluster lets a group of similar queries select its own top keys, so the mass rises. The mass gain shrinks with each doubling beyond 16 clusters, and beyond 32 clusters pose varies within about 2 AUC@3 points. All reported numbers use $G{=}128$.

\paragraph{Selecting individual keys.} Observation~3 suggests that the top keys should be selected individually as they are scattered. To test this, we cluster the keys with $k$-means and select whole key clusters instead, as AdaCluster~\cite{adacluster} does (\cref{tab:kclust}). At the same budget, selecting key clusters lowers both the retained attention mass and fine pose accuracy. We believe a key cluster that contains one needed key also contains many keys that no query needs, so it spends budget on keys that carry little weight. The drop in pose accuracy appears only at tight thresholds, 4.73 points of AUC@3 with AUC@30 nearly unchanged, suggesting that the keys missed by key clusters matter most for fine pose.

\begin{table}[t]
\centering\renewcommand{\arraystretch}{0.85}
\caption{\textbf{Clustering the key side is harmful, supporting our observation that top keys are scattered.} DA3 on HiRoom, 10\% budget. Selecting top key clusters lowers mass, AUC@3 and F1.}
\label{tab:kclust}
\setlength{\tabcolsep}{5pt}
\footnotesize\setlength{\tabcolsep}{3.2pt}
\begin{tabular}{@{}lcccc@{}}
\toprule
\textbf{Method} & Mass$^\uparrow$ & AUC@30$^\uparrow$ & AUC@3$^\uparrow$ & F1$^\uparrow$ \\
\midrule
\textbf{\ours} (10\%) & 0.771 & 95.59 & 79.56 & 0.860 \\
\quad + clustering the keys & 0.625 & 95.77 & 74.83 & 0.840 \\
\midrule
$\Delta$ & $-0.146$ & $+0.18$ & $-4.73$ & $-0.020$ \\
\bottomrule
\end{tabular}
\end{table}

\subsection{Understanding the Top and Coverage Keys}
\label{sec:keysets}
We hypothesize that the top keys of Observation~1 are crucial to performance, while coverage keys approximate the rest. To test this, we edit the dense attention of DA3 on HiRoom in all 14 global layers, using each query's exact top keys rather than per-cluster selection.

\paragraph{Top keys are essential primarily in the correspondence heads.} We first remove each query's top 1\% of keys and, as a control, as many random keys. Removing the top keys collapses DA3 on every metric (from 80.2 to 0.0 AUC@3), while removing the random keys leaves it unchanged (\cref{tab:keysets}). Pose thus depends on a small set of keys specific to each query. We then remove the top keys in one head type of Observation~4 at a time (\cref{fig:heads}). Without the top keys of its correspondence heads, DA3 fails on every metric. Without the top keys of its anchor heads, fine pose drops by a third while AUC@30 changes little, consistent with the roles of Observation~4. Without the top keys of its diffuse heads, fine pose drops only slightly, despite the largest mass drop among the three head types. This suggests that top keys matter most as cross-view correspondences.

\begin{table}[t]
\centering\renewcommand{\arraystretch}{0.85}
\caption{\textbf{DA3 needs top keys in its correspondence heads and coverage keys in its diffuse heads.} Dense DA3 on HiRoom, with each query's exact top keys in all global layers.}
\label{tab:keysets}
\footnotesize\setlength{\tabcolsep}{3pt}
\begin{tabular}{@{}lccc@{}}
\toprule
\textbf{Keys of each query} & Mass & AUC@30$^\uparrow$ & AUC@3$^\uparrow$ \\
\midrule
All keys (dense) & 1.00 & 95.92 & 80.20 \\
\midrule
\multicolumn{4}{@{}l}{\textit{Top keys}} \\
Remove its top 1\% & 0.42 & 1.52 & 0.00 \\
Remove 1\% random keys & 0.99 & 95.94 & 80.07 \\
Remove top 1\% in correspondence heads & 0.80 & 1.33 & 0.00 \\
Remove top 1\% in anchor heads & 0.92 & 91.97 & 52.30 \\
Remove top 1\% in diffuse heads & 0.69 & 96.63 & 77.47 \\
\midrule
\multicolumn{4}{@{}l}{\textit{Coverage keys}} \\
Keep only its top 5\% & 0.82 & 94.31 & 68.40 \\
\quad + tail as the mean of its values & 0.82 & 96.14 & 81.08 \\
\quad + 5\% weighted coverage keys & 0.83 & 95.93 & 80.23 \\
\qquad only in correspondence heads & 0.82 & 94.17 & 67.80 \\
\qquad only in anchor heads & 0.82 & 94.35 & 68.48 \\
\qquad only in diffuse heads & 0.83 & 95.94 & 79.81 \\
\bottomrule
\end{tabular}
\end{table}

\paragraph{Coverage keys estimate the tail primarily in the diffuse heads.} Retained mass alone does not explain the gain from coverage keys, as the top 5\% plus 5\% weighted coverage keys keep less mass than the top 10\% (0.83 against 0.89) but reach higher accuracy (80.2 against 72.5 AUC@3). Dropping all keys outside each query's exact top 5\%, its tail $\bar{\mathcal{I}}$, lowers AUC@3 by 12 points (\cref{tab:keysets}), although the tail holds only a sixth of the mass. Replacing the tail by a single key holding the plain mean of its values, $\frac{1}{|\bar{\mathcal{I}}|}\sum_{j\in\bar{\mathcal{I}}} v_j$, weighted by the tail's true mass, restores dense accuracy. The model thus needs the tail's mass and an estimate of its values, which weighted coverage keys provide. Weighted coverage keys in the diffuse heads alone recover nearly all of this gain, and in the other heads none of it. We believe the two kinds of keys serve different heads, with top keys providing the correspondences of the correspondence heads and coverage keys the scene-level context of the diffuse heads. More details are in the Supplementary Materials.

\section{Conclusion}
\label{sec:conclusion}
We presented \ours, a training-free sparse attention operator for geometric foundation models that selects the top keys of each query instead of sampling keys. Our analysis shows that the top keys are important and shared by similar queries. Selection retains most of the attention mass and maintains accuracy even when each query attends to a small fraction of the keys. Fixed structures do not target these top keys and, as a result, retain less attention mass and require attending to more keys. We then leverage the properties of the top keys to make this selection lightweight, so it accelerates DA3 and \vggto by up to 7.0$\times$ at 512 views. On both backbones, it achieves state-of-the-art or competitive accuracy among prior training-free sparse methods. We believe that the top keys can not only accelerate these models but also have the potential to provide unique understanding and insight into multi-view attention.

\section*{LLM Usage Statement}
We used Claude (Anthropic) in this work.
It worked as a coding agent under our direction to write implementation, evaluation and plotting code, helped run our experiments, and edited text.
It was not used to develop the core research ideas or the method, or to create data.
We reviewed and tested all code, checked every reported number and citation against its source, and take full responsibility for the final content of this paper.

{
    \small
    \bibliographystyle{ieeenat_fullname}
    \bibliography{main}

\begin{thebibliography}{67}
\providecommand{\natexlab}[1]{#1}
\providecommand{\url}[1]{\texttt{#1}}
\expandafter\ifx\csname urlstyle\endcsname\relax
  \providecommand{\doi}[1]{doi: #1}\else
  \providecommand{\doi}{doi: \begingroup \urlstyle{rm}\Url}\fi

\bibitem[Aan{\ae}s et~al.(2016)Aan{\ae}s, Jensen, Vogiatzis, Tola, and Dahl]{aanaes2016large}
Henrik Aan{\ae}s, Rasmus~Ramsb{\o}l Jensen, George Vogiatzis, Engin Tola, and Anders~Bjorholm Dahl.
\newblock Large-scale data for multiple-view stereopsis.
\newblock \emph{International Journal of Computer Vision (IJCV)}, 120\penalty0 (2):\penalty0 153--168, 2016.

\bibitem[Barron et~al.(2022)Barron, Mildenhall, Verbin, Srinivasan, and Hedman]{barron2022mipnerf360}
Jonathan~T. Barron, Ben Mildenhall, Dor Verbin, Pratul~P. Srinivasan, and Peter Hedman.
\newblock {Mip-NeRF 360}: Unbounded anti-aliased neural radiance fields.
\newblock In \emph{Proceedings of the IEEE/CVF Conference on Computer Vision and Pattern Recognition (CVPR)}, 2022.

\bibitem[Beltagy et~al.(2020)Beltagy, Peters, and Cohan]{beltagy2020longformer}
Iz Beltagy, Matthew~E. Peters, and Arman Cohan.
\newblock Longformer: The long-document transformer.
\newblock \emph{arXiv preprint arXiv:2004.05150}, 2020.

\bibitem[Chen et~al.(2026)Chen, Qiu, Li, Patrikar, and Scherer]{chen2025confidence}
Yutian Chen, Yuheng Qiu, Ruogu Li, Jay Patrikar, and Sebastian Scherer.
\newblock {Co-Me}: Confidence guided token merging for visual geometric transformers.
\newblock In \emph{Proceedings of the IEEE/CVF Conference on Computer Vision and Pattern Recognition (CVPR)}, 2026.

\bibitem[Child et~al.(2019)Child, Gray, Radford, and Sutskever]{child2019generating}
Rewon Child, Scott Gray, Alec Radford, and Ilya Sutskever.
\newblock Generating long sequences with sparse transformers.
\newblock \emph{arXiv preprint arXiv:1904.10509}, 2019.

\bibitem[Choromanski et~al.(2021)Choromanski, Likhosherstov, Dohan, Song, Gane, Sarlos, Hawkins, Davis, Mohiuddin, Kaiser, Belanger, Colwell, and Weller]{choromanski2021performer}
Krzysztof Choromanski, Valerii Likhosherstov, David Dohan, Xingyou Song, Andreea Gane, Tamas Sarlos, Peter Hawkins, Jared Davis, Afroz Mohiuddin, {\L}ukasz Kaiser, David Belanger, Lucy Colwell, and Adrian Weller.
\newblock Rethinking attention with performers.
\newblock In \emph{International Conference on Learning Representations (ICLR)}, 2021.

\bibitem[Dai et~al.(2017)Dai, Chang, Savva, Halber, Funkhouser, and Nie{\ss}ner]{dai2017scannet}
Angela Dai, Angel~X. Chang, Manolis Savva, Maciej Halber, Thomas Funkhouser, and Matthias Nie{\ss}ner.
\newblock {ScanNet}: Richly-annotated {3D} reconstructions of indoor scenes.
\newblock In \emph{Proceedings of the IEEE/CVF Conference on Computer Vision and Pattern Recognition (CVPR)}, 2017.

\bibitem[Dao(2024)]{dao2024flashattention2}
Tri Dao.
\newblock {FlashAttention-2}: Faster attention with better parallelism and work partitioning.
\newblock In \emph{International Conference on Learning Representations (ICLR)}, 2024.

\bibitem[Dao et~al.(2022)Dao, Fu, Ermon, Rudra, and R{\'e}]{dao2022flashattention}
Tri Dao, Daniel~Y. Fu, Stefano Ermon, Atri Rudra, and Christopher R{\'e}.
\newblock {FlashAttention}: Fast and memory-efficient exact attention with {IO}-awareness.
\newblock In \emph{Advances in Neural Information Processing Systems (NeurIPS)}, 2022.

\bibitem[Daras et~al.(2020)Daras, Kitaev, Odena, and Dimakis]{daras2020smyrf}
Giannis Daras, Nikita Kitaev, Augustus Odena, and Alexandros~G. Dimakis.
\newblock {SMYRF}: Efficient attention using asymmetric clustering.
\newblock In \emph{Advances in Neural Information Processing Systems (NeurIPS)}, 2020.

\bibitem[{DeepSeek-AI}(2025)]{deepseekai2025deepseek}
{DeepSeek-AI}.
\newblock {DeepSeek-V3.2}: Pushing the frontier of open large language models.
\newblock \emph{arXiv preprint arXiv:2512.02556}, 2025.

\bibitem[Deng et~al.(2026)Deng, Li, Wang, Wang, Chen, Yang, and Hu]{deng2026saf3r}
Jianing Deng, Yuanzhe Li, Jialu Wang, Song Wang, Tianlong Chen, Huanrui Yang, and Jingtong Hu.
\newblock {SAF3R}: Dynamic sparse attention for feed-forward {3D} reconstruction transformers.
\newblock In \emph{Proceedings of the European Conference on Computer Vision (ECCV)}, 2026.

\bibitem[Dosovitskiy et~al.(2021)Dosovitskiy, Beyer, Kolesnikov, Weissenborn, Zhai, Unterthiner, Dehghani, Minderer, Heigold, Gelly, Uszkoreit, and Houlsby]{dosovitskiy2021image}
Alexey Dosovitskiy, Lucas Beyer, Alexander Kolesnikov, Dirk Weissenborn, Xiaohua Zhai, Thomas Unterthiner, Mostafa Dehghani, Matthias Minderer, Georg Heigold, Sylvain Gelly, Jakob Uszkoreit, and Neil Houlsby.
\newblock An image is worth 16x16 words: Transformers for image recognition at scale.
\newblock In \emph{International Conference on Learning Representations (ICLR)}, 2021.

\bibitem[Elflein et~al.(2025)Elflein, Zhou, and Leal-Taix{\'e}]{elflein2025light3r}
Sven Elflein, Qunjie Zhou, and Laura Leal-Taix{\'e}.
\newblock {Light3R-SfM}: Towards feed-forward structure-from-motion.
\newblock In \emph{Proceedings of the IEEE/CVF Conference on Computer Vision and Pattern Recognition (CVPR)}, 2025.

\bibitem[Jiang et~al.(2024)Jiang, Li, Zhang, Wu, Luo, Ahn, Han, Abdi, Li, Lin, Yang, and Qiu]{jiang2024minference}
Huiqiang Jiang, Yucheng Li, Chengruidong Zhang, Qianhui Wu, Xufang Luo, Surin Ahn, Zhenhua Han, Amir~H. Abdi, Dongsheng Li, Chin-Yew Lin, Yuqing Yang, and Lili Qiu.
\newblock {MInference} 1.0: Accelerating pre-filling for long-context {LLMs} via dynamic sparse attention.
\newblock In \emph{Advances in Neural Information Processing Systems (NeurIPS)}, 2024.

\bibitem[Keetha et~al.(2026)Keetha, M{\"u}ller, Sch{\"o}nberger, Porzi, Zhang, Fischer, Knapitsch, Zauss, Weber, Antunes, Luiten, Lopez-Antequera, Rota~Bul{\`o}, Richardt, Ramanan, Scherer, and Kontschieder]{keetha2025mapanything}
Nikhil Keetha, Norman M{\"u}ller, Johannes Sch{\"o}nberger, Lorenzo Porzi, Yuchen Zhang, Tobias Fischer, Arno Knapitsch, Duncan Zauss, Ethan Weber, Nelson Antunes, Jonathon Luiten, Manuel Lopez-Antequera, Samuel Rota~Bul{\`o}, Christian Richardt, Deva Ramanan, Sebastian Scherer, and Peter Kontschieder.
\newblock {MapAnything}: Universal feed-forward metric {3D} reconstruction.
\newblock In \emph{International Conference on 3D Vision (3DV)}, 2026.

\bibitem[Kim et~al.(2026)Kim, Song, Lew, Hwangbo, Lee, and Yoon]{kim2026hess}
Yongsung Kim, Wooseok Song, Jaihyun Lew, Hun Hwangbo, Jaehoon Lee, and Sungroh Yoon.
\newblock {HeSS}: Head sensitivity score for sparsity redistribution in {VGGT}.
\newblock In \emph{Proceedings of the IEEE/CVF Conference on Computer Vision and Pattern Recognition (CVPR)}, 2026.

\bibitem[Kitaev et~al.(2020)Kitaev, Kaiser, and Levskaya]{kitaev2020reformer}
Nikita Kitaev, {\L}ukasz Kaiser, and Anselm Levskaya.
\newblock Reformer: The efficient transformer.
\newblock In \emph{International Conference on Learning Representations (ICLR)}, 2020.

\bibitem[Knapitsch et~al.(2017)Knapitsch, Park, Zhou, and Koltun]{knapitsch2017tanks}
Arno Knapitsch, Jaesik Park, Qian-Yi Zhou, and Vladlen Koltun.
\newblock {Tanks and Temples}: Benchmarking large-scale scene reconstruction.
\newblock \emph{ACM Transactions on Graphics (TOG)}, 36\penalty0 (4):\penalty0 78:1--78:13, 2017.

\bibitem[Lai et~al.(2025)Lai, Lu, Luo, Ma, and Zhou]{lai2025flexprefill}
Xunhao Lai, Jianqiao Lu, Yao Luo, Yiyuan Ma, and Xun Zhou.
\newblock {FlexPrefill}: A context-aware sparse attention mechanism for efficient long-sequence inference.
\newblock In \emph{International Conference on Learning Representations (ICLR)}, 2025.

\bibitem[Leroy et~al.(2024)Leroy, Cabon, and Revaud]{anon2024grounding}
Vincent Leroy, Yohann Cabon, and J{\'e}r{\^o}me Revaud.
\newblock Grounding image matching in {3D} with {MASt3R}.
\newblock In \emph{Proceedings of the European Conference on Computer Vision (ECCV)}, 2024.

\bibitem[Lin et~al.(2026)Lin, Chen, Liew, Chen, Li, Zhao, Peng, Guo, Zhou, Shi, Feng, and Kang]{lin2025depth}
Haotong Lin, Sili Chen, Jun~Hao Liew, Donny~Y. Chen, Zhenyu Li, Yang Zhao, Sida Peng, Hengkai Guo, Xiaowei Zhou, Guang Shi, Jiashi Feng, and Bingyi Kang.
\newblock {Depth Anything 3}: Recovering the visual space from any views.
\newblock In \emph{International Conference on Learning Representations (ICLR)}, 2026.

\bibitem[Liu et~al.(2026)Liu, Wang, Wang, Sun, and Xu]{losa}
Enhuai Liu, Yunke Wang, Yutong Wang, Changming Sun, and Chang Xu.
\newblock {LoSA}: Near-lossless sparse attention for training-free video diffusion acceleration.
\newblock \emph{arXiv preprint arXiv:2608.12032}, 2026.

\bibitem[Lu et~al.(2025)Lu, Jiang, Liu, Du, Jiang, Hong, Liu, He, Yuan, Wang, Huang, Yuan, Xu, Xu, Lai, Chen, Zheng, Yan, Su, Wu, Zhang, Yang, Zhou, Zhang, and Qiu]{lu2025moba}
Enzhe Lu, Zhejun Jiang, Jingyuan Liu, Yulun Du, Tao Jiang, Chao Hong, Shaowei Liu, Weiran He, Enming Yuan, Yuzhi Wang, Zhiqi Huang, Huan Yuan, Suting Xu, Xinran Xu, Guokun Lai, Yanru Chen, Huabin Zheng, Junjie Yan, Jianlin Su, Yuxin Wu, Yutao Zhang, Zhilin Yang, Xinyu Zhou, Mingxing Zhang, and Jiezhong Qiu.
\newblock {MoBA}: Mixture of block attention for long-context {LLMs}.
\newblock In \emph{Advances in Neural Information Processing Systems (NeurIPS)}, 2025.

\bibitem[Oquab et~al.(2024)Oquab, Darcet, Moutakanni, Vo, Szafraniec, Khalidov, Fernandez, Haziza, Massa, El-Nouby, Assran, Ballas, Galuba, Howes, Huang, Li, Misra, Rabbat, Sharma, Synnaeve, Xu, J{\'e}gou, Mairal, Labatut, Joulin, and Bojanowski]{oquab2024dinov2}
Maxime Oquab, Timoth{\'e}e Darcet, Th{\'e}o Moutakanni, Huy Vo, Marc Szafraniec, Vasil Khalidov, Pierre Fernandez, Daniel Haziza, Francisco Massa, Alaaeldin El-Nouby, Mahmoud Assran, Nicolas Ballas, Wojciech Galuba, Russell Howes, Po-Yao Huang, Shang-Wen Li, Ishan Misra, Michael Rabbat, Vasu Sharma, Gabriel Synnaeve, Hu Xu, Herv{\'e} J{\'e}gou, Julien Mairal, Patrick Labatut, Armand Joulin, and Piotr Bojanowski.
\newblock {DINOv2}: Learning robust visual features without supervision.
\newblock \emph{Transactions on Machine Learning Research (TMLR)}, 2024.

\bibitem[Pan et~al.(2024)Pan, Bar{\'a}th, Pollefeys, and Sch{\"o}nberger]{pan2024glomap}
Linfei Pan, D{\'a}niel Bar{\'a}th, Marc Pollefeys, and Johannes~L. Sch{\"o}nberger.
\newblock Global structure-from-motion revisited.
\newblock In \emph{Proceedings of the European Conference on Computer Vision (ECCV)}, 2024.

\bibitem[Pont-Tuset et~al.(2017)Pont-Tuset, Perazzi, Caelles, Arbel{\'a}ez, Sorkine-Hornung, and Van~Gool]{pont2017davis}
Jordi Pont-Tuset, Federico Perazzi, Sergi Caelles, Pablo Arbel{\'a}ez, Alex Sorkine-Hornung, and Luc Van~Gool.
\newblock The 2017 {DAVIS} challenge on video object segmentation.
\newblock \emph{arXiv preprint arXiv:1704.00675}, 2017.

\bibitem[Reizenstein et~al.(2021)Reizenstein, Shapovalov, Henzler, Sbordone, Labatut, and Novotny]{reizenstein2021common}
Jeremy Reizenstein, Roman Shapovalov, Philipp Henzler, Luca Sbordone, Patrick Labatut, and David Novotny.
\newblock Common objects in {3D}: Large-scale learning and evaluation of real-life {3D} category reconstruction.
\newblock In \emph{Proceedings of the IEEE/CVF International Conference on Computer Vision (ICCV)}, 2021.

\bibitem[Ren et~al.(2026)Ren, Tan, and Han]{ren2026speed3r}
Weining Ren, Xiao Tan, and Kai Han.
\newblock {Speed3R}: Sparse feed-forward {3D} reconstruction models.
\newblock In \emph{Proceedings of the IEEE/CVF Conference on Computer Vision and Pattern Recognition (CVPR) Findings}, 2026.

\bibitem[Roy et~al.(2021)Roy, Saffar, Vaswani, and Grangier]{roy2021efficient}
Aurko Roy, Mohammad Saffar, Ashish Vaswani, and David Grangier.
\newblock Efficient content-based sparse attention with routing transformers.
\newblock \emph{Transactions of the Association for Computational Linguistics (TACL)}, 9:\penalty0 53--68, 2021.

\bibitem[Sch{\"o}nberger and Frahm(2016)]{schoenberger2016sfm}
Johannes~L. Sch{\"o}nberger and Jan-Michael Frahm.
\newblock Structure-from-motion revisited.
\newblock In \emph{Proceedings of the IEEE/CVF Conference on Computer Vision and Pattern Recognition (CVPR)}, 2016.

\bibitem[Sch{\"o}nberger et~al.(2016)Sch{\"o}nberger, Zheng, Frahm, and Pollefeys]{schoenberger2016mvs}
Johannes~L. Sch{\"o}nberger, Enliang Zheng, Jan-Michael Frahm, and Marc Pollefeys.
\newblock Pixelwise view selection for unstructured multi-view stereo.
\newblock In \emph{Proceedings of the European Conference on Computer Vision (ECCV)}, 2016.

\bibitem[Sch{\"o}ps et~al.(2017)Sch{\"o}ps, Sch{\"o}nberger, Galliani, Sattler, Schindler, Pollefeys, and Geiger]{schops2017multi}
Thomas Sch{\"o}ps, Johannes~L. Sch{\"o}nberger, Silvano Galliani, Torsten Sattler, Konrad Schindler, Marc Pollefeys, and Andreas Geiger.
\newblock A multi-view stereo benchmark with high-resolution images and multi-camera videos.
\newblock In \emph{Proceedings of the IEEE/CVF Conference on Computer Vision and Pattern Recognition (CVPR)}, 2017.

\bibitem[Shah et~al.(2024)Shah, Bikshandi, Zhang, Thakkar, Ramani, and Dao]{shah2024flashattention3}
Jay Shah, Ganesh Bikshandi, Ying Zhang, Vijay Thakkar, Pradeep Ramani, and Tri Dao.
\newblock {FlashAttention-3}: Fast and accurate attention with asynchrony and low-precision.
\newblock In \emph{Advances in Neural Information Processing Systems (NeurIPS)}, 2024.

\bibitem[Shen et~al.(2026)Shen, Zhang, Qu, Zheng, Ji, Zhang, and Cao]{shen2025fastvggt}
You Shen, Zhipeng Zhang, Yansong Qu, Xiawu Zheng, Jiayi Ji, Shengchuan Zhang, and Liujuan Cao.
\newblock {FastVGGT}: Fast visual geometry transformer.
\newblock In \emph{International Conference on Learning Representations (ICLR)}, 2026.

\bibitem[Shotton et~al.(2013)Shotton, Glocker, Zach, Izadi, Criminisi, and Fitzgibbon]{shotton2013scene}
Jamie Shotton, Ben Glocker, Christopher Zach, Shahram Izadi, Antonio Criminisi, and Andrew Fitzgibbon.
\newblock Scene coordinate regression forests for camera relocalization in {RGB-D} images.
\newblock In \emph{Proceedings of the IEEE/CVF Conference on Computer Vision and Pattern Recognition (CVPR)}, 2013.

\bibitem[Shu et~al.(2026)Shu, Lin, Xie, Yin, Li, Pu, Li, Yao, Cao, Guo, and Long]{shu2025litevggt}
Zhijian Shu, Cheng Lin, Tao Xie, Wei Yin, Ben Li, Zhiyuan Pu, Weize Li, Yao Yao, Xun Cao, Xiaoyang Guo, and Xiao-Xiao Long.
\newblock {LiteVGGT}: Boosting vanilla {VGGT} via geometry-aware cached token merging.
\newblock In \emph{Proceedings of the IEEE/CVF Conference on Computer Vision and Pattern Recognition (CVPR)}, 2026.

\bibitem[Sturm et~al.(2012)Sturm, Engelhard, Endres, Burgard, and Cremers]{sturm2012benchmark}
J{\"u}rgen Sturm, Nikolas Engelhard, Felix Endres, Wolfram Burgard, and Daniel Cremers.
\newblock A benchmark for the evaluation of {RGB-D} {SLAM} systems.
\newblock In \emph{IEEE/RSJ International Conference on Intelligent Robots and Systems (IROS)}, pages 573--580, 2012.

\bibitem[Sun et~al.(2026)Sun, Zhu, Lou, Yang, Tang, Zhang, Wang, and Zhang]{sun2025avggt}
Xianbing Sun, Zhikai Zhu, Zhengyu Lou, Bo Yang, Jinyang Tang, Liqing Zhang, He Wang, and Jianfu Zhang.
\newblock {AVGGT}: Rethinking global attention for accelerating {VGGT}.
\newblock In \emph{Proceedings of the IEEE/CVF Conference on Computer Vision and Pattern Recognition (CVPR)}, 2026.

\bibitem[Tan et~al.(2026)Tan, Wang, Qiao, Zhang, Bai, Gong, Jin, and Li]{adacluster}
Haoyue Tan, Shengnan Wang, Yulin Qiao, Juncheng Zhang, Youhui Bai, Ping Gong, Zewen Jin, and Cheng Li.
\newblock {AdaCluster}: Adaptive query-key clustering for sparse attention in video generation.
\newblock In \emph{Proceedings of the IEEE/CVF Conference on Computer Vision and Pattern Recognition (CVPR)}, 2026.

\bibitem[Tang et~al.(2024)Tang, Zhao, Zhu, Xiao, Kasikci, and Han]{tang2024quest}
Jiaming Tang, Yilong Zhao, Kan Zhu, Guangxuan Xiao, Baris Kasikci, and Song Han.
\newblock {Quest}: Query-aware sparsity for efficient long-context {LLM} inference.
\newblock In \emph{International Conference on Machine Learning (ICML)}, 2024.

\bibitem[Tang et~al.(2025)Tang, Fan, Wang, Xu, Ranjan, Schwing, and Yan]{tang2025dust3r}
Zhenggang Tang, Yuchen Fan, Dilin Wang, Hongyu Xu, Rakesh Ranjan, Alexander Schwing, and Zhicheng Yan.
\newblock {MV-DUSt3R+}: Single-stage scene reconstruction from sparse views in 2 seconds.
\newblock In \emph{Proceedings of the IEEE/CVF Conference on Computer Vision and Pattern Recognition (CVPR)}, 2025.

\bibitem[Tillet et~al.(2019)Tillet, Kung, and Cox]{tillet2019triton}
Philippe Tillet, H.~T. Kung, and David Cox.
\newblock Triton: An intermediate language and compiler for tiled neural network computations.
\newblock In \emph{Proceedings of the 3rd ACM SIGPLAN International Workshop on Machine Learning and Programming Languages (MAPL)}, pages 10--19, 2019.

\bibitem[Vaswani et~al.(2017)Vaswani, Shazeer, Parmar, Uszkoreit, Jones, Gomez, Kaiser, and Polosukhin]{vaswani2017attention}
Ashish Vaswani, Noam Shazeer, Niki Parmar, Jakob Uszkoreit, Llion Jones, Aidan~N. Gomez, {\L}ukasz Kaiser, and Illia Polosukhin.
\newblock Attention is all you need.
\newblock In \emph{Advances in Neural Information Processing Systems (NeurIPS)}, 2017.

\bibitem[Vyas et~al.(2020)Vyas, Katharopoulos, and Fleuret]{vyas2020fast}
Apoorv Vyas, Angelos Katharopoulos, and Fran{\c{c}}ois Fleuret.
\newblock Fast transformers with clustered attention.
\newblock In \emph{Advances in Neural Information Processing Systems (NeurIPS)}, 2020.

\bibitem[Wang et~al.(2026{\natexlab{a}})Wang, Schmidt, Piekenbrinck, and Leibe]{wang2025faster}
Chung-Shien~Brian Wang, Christian Schmidt, Jens Piekenbrinck, and Bastian Leibe.
\newblock Block-sparse global attention for efficient multi-view geometry transformers.
\newblock In \emph{Proceedings of the IEEE/CVF Conference on Computer Vision and Pattern Recognition (CVPR)}, 2026{\natexlab{a}}.

\bibitem[Wang and Agapito(2025)]{wang2025reconstruction}
Hengyi Wang and Lourdes Agapito.
\newblock {3D} reconstruction with spatial memory.
\newblock In \emph{International Conference on 3D Vision (3DV)}, 2025.

\bibitem[Wang et~al.(2024{\natexlab{a}})Wang, Karaev, Rupprecht, and Novotny]{wang2024vggsfm}
Jianyuan Wang, Nikita Karaev, Christian Rupprecht, and David Novotny.
\newblock {VGGSfM}: Visual geometry grounded deep structure from motion.
\newblock In \emph{Proceedings of the IEEE/CVF Conference on Computer Vision and Pattern Recognition (CVPR)}, 2024{\natexlab{a}}.

\bibitem[Wang et~al.(2025{\natexlab{a}})Wang, Chen, Karaev, Vedaldi, Rupprecht, and Novotny]{wang2025vggt}
Jianyuan Wang, Minghao Chen, Nikita Karaev, Andrea Vedaldi, Christian Rupprecht, and David Novotny.
\newblock {VGGT}: Visual geometry grounded transformer.
\newblock In \emph{Proceedings of the IEEE/CVF Conference on Computer Vision and Pattern Recognition (CVPR)}, 2025{\natexlab{a}}.

\bibitem[Wang et~al.(2026{\natexlab{b}})Wang, Chen, Zhang, Karaev, Sch{\"o}nberger, Labatut, Bojanowski, Novotny, Vedaldi, and Rupprecht]{wang2026vggto}
Jianyuan Wang, Minghao Chen, Shangzhan Zhang, Nikita Karaev, Johannes Sch{\"o}nberger, Patrick Labatut, Piotr Bojanowski, David Novotny, Andrea Vedaldi, and Christian Rupprecht.
\newblock {VGGT}-{$\Omega$}.
\newblock In \emph{Proceedings of the IEEE/CVF Conference on Computer Vision and Pattern Recognition (CVPR)}, 2026{\natexlab{b}}.

\bibitem[Wang et~al.(2025{\natexlab{b}})Wang, Zhang, Holynski, Efros, and Kanazawa]{anon2025continuous}
Qianqian Wang, Yifei Zhang, Aleksander Holynski, Alexei~A. Efros, and Angjoo Kanazawa.
\newblock Continuous {3D} perception model with persistent state.
\newblock In \emph{Proceedings of the IEEE/CVF Conference on Computer Vision and Pattern Recognition (CVPR)}, 2025{\natexlab{b}}.

\bibitem[Wang et~al.(2020)Wang, Li, Khabsa, Fang, and Ma]{wang2020linformer}
Sinong Wang, Belinda~Z. Li, Madian Khabsa, Han Fang, and Hao Ma.
\newblock Linformer: Self-attention with linear complexity.
\newblock \emph{arXiv preprint arXiv:2006.04768}, 2020.

\bibitem[Wang et~al.(2024{\natexlab{b}})Wang, Leroy, Cabon, Chidlovskii, and Revaud]{wang2024dust3r}
Shuzhe Wang, Vincent Leroy, Yohann Cabon, Boris Chidlovskii, and J{\'e}r{\^o}me Revaud.
\newblock {DUSt3R}: Geometric {3D} vision made easy.
\newblock In \emph{Proceedings of the IEEE/CVF Conference on Computer Vision and Pattern Recognition (CVPR)}, 2024{\natexlab{b}}.

\bibitem[Wang et~al.(2026{\natexlab{c}})Wang, Meiner, Shubham, De~La~Parra, and Kumar]{wang2025httm}
Weitian Wang, Lukas Meiner, Rai Shubham, Cecilia De~La~Parra, and Akash Kumar.
\newblock {HTTM}: Head-wise temporal token merging for faster {VGGT}.
\newblock In \emph{Proceedings of the IEEE/CVF Conference on Computer Vision and Pattern Recognition (CVPR)}, 2026{\natexlab{c}}.

\bibitem[Wang et~al.(2026{\natexlab{d}})Wang, Zhou, Zhu, Chang, Zhou, Li, Chen, Pang, Shen, and He]{wang2025pi}
Yifan Wang, Jianjun Zhou, Haoyi Zhu, Wenzheng Chang, Yang Zhou, Zizun Li, Junyi Chen, Jiangmiao Pang, Chunhua Shen, and Tong He.
\newblock $\pi^3$: Permutation-equivariant visual geometry learning.
\newblock In \emph{International Conference on Learning Representations (ICLR)}, 2026{\natexlab{d}}.

\bibitem[Wang and Xu(2026)]{wang2025flashvggt}
Zipeng Wang and Dan Xu.
\newblock {FlashVGGT}: Efficient and scalable visual geometry transformers with compressed descriptor attention.
\newblock In \emph{Proceedings of the IEEE/CVF Conference on Computer Vision and Pattern Recognition (CVPR)}, 2026.

\bibitem[Xi et~al.(2025)Xi, Yang, Zhao, Xu, Li, Li, Lin, Cai, Zhang, Li, Chen, Stoica, Keutzer, and Han]{xi2025svg}
Haocheng Xi, Shuo Yang, Yilong Zhao, Chenfeng Xu, Muyang Li, Xiuyu Li, Yujun Lin, Han Cai, Jintao Zhang, Dacheng Li, Jianfei Chen, Ion Stoica, Kurt Keutzer, and Song Han.
\newblock Sparse {Video-Gen}: Accelerating video diffusion transformers with spatial-temporal sparsity.
\newblock In \emph{International Conference on Machine Learning (ICML)}, 2025.

\bibitem[Xu et~al.(2025)Xu, Xiao, Huang, Guo, and Han]{xu2025xattention}
Ruyi Xu, Guangxuan Xiao, Haofeng Huang, Junxian Guo, and Song Han.
\newblock {XAttention}: Block sparse attention with antidiagonal scoring.
\newblock In \emph{International Conference on Machine Learning (ICML)}, 2025.

\bibitem[Yang et~al.(2025{\natexlab{a}})Yang, Sax, Liang, Henaff, Tang, Cao, Chai, Meier, and Feiszli]{yang2025fast3r}
Jianing Yang, Alexander Sax, Kevin~J. Liang, Mikael Henaff, Hao Tang, Ang Cao, Joyce Chai, Franziska Meier, and Matt Feiszli.
\newblock {Fast3R}: Towards {3D} reconstruction of 1000+ images in one forward pass.
\newblock In \emph{Proceedings of the IEEE/CVF Conference on Computer Vision and Pattern Recognition (CVPR)}, 2025{\natexlab{a}}.

\bibitem[Yang et~al.(2025{\natexlab{b}})Yang, Xi, Zhao, Li, Zhang, Cai, Lin, Li, Xu, Peng, Chen, Han, Keutzer, and Stoica]{yang2025svg2}
Shuo Yang, Haocheng Xi, Yilong Zhao, Muyang Li, Jintao Zhang, Han Cai, Yujun Lin, Xiuyu Li, Chenfeng Xu, Kelly Peng, Jianfei Chen, Song Han, Kurt Keutzer, and Ion Stoica.
\newblock Sparse {VideoGen2}: Accelerate video generation with sparse attention via semantic-aware permutation.
\newblock In \emph{Advances in Neural Information Processing Systems (NeurIPS)}, 2025{\natexlab{b}}.

\bibitem[Yao et~al.(2018)Yao, Luo, Li, Fang, and Quan]{yao2018mvsnet}
Yao Yao, Zixin Luo, Shiwei Li, Tian Fang, and Long Quan.
\newblock {MVSNet}: Depth inference for unstructured multi-view stereo.
\newblock In \emph{Proceedings of the European Conference on Computer Vision (ECCV)}, 2018.

\bibitem[Yeshwanth et~al.(2023)Yeshwanth, Liu, Nie{\ss}ner, and Dai]{yeshwanth2023scannet}
Chandan Yeshwanth, Yueh-Cheng Liu, Matthias Nie{\ss}ner, and Angela Dai.
\newblock {ScanNet++}: A high-fidelity dataset of {3D} indoor scenes.
\newblock In \emph{Proceedings of the IEEE/CVF International Conference on Computer Vision (ICCV)}, 2023.

\bibitem[Yuan et~al.(2025)Yuan, Gao, Dai, Luo, Zhao, Zhang, Xie, Wei, Wang, Xiao, Wang, Ruan, Zhang, Liang, and Zeng]{yuan2025native}
Jingyang Yuan, Huazuo Gao, Damai Dai, Junyu Luo, Liang Zhao, Zhengyan Zhang, Zhenda Xie, Y.~X. Wei, Lean Wang, Zhiping Xiao, Yuqing Wang, Chong Ruan, Ming Zhang, Wenfeng Liang, and Wangding Zeng.
\newblock Native sparse attention: Hardware-aligned and natively trainable sparse attention.
\newblock In \emph{Proceedings of the Annual Meeting of the Association for Computational Linguistics (ACL)}, 2025.

\bibitem[Zaheer et~al.(2020)Zaheer, Guruganesh, Dubey, Ainslie, Alberti, Ontanon, Pham, Ravula, Wang, Yang, and Ahmed]{zaheer2020bigbird}
Manzil Zaheer, Guru Guruganesh, Avinava Dubey, Joshua Ainslie, Chris Alberti, Santiago Ontanon, Philip Pham, Anirudh Ravula, Qifan Wang, Li Yang, and Amr Ahmed.
\newblock {Big Bird}: Transformers for longer sequences.
\newblock In \emph{Advances in Neural Information Processing Systems (NeurIPS)}, 2020.

\bibitem[Zhang et~al.(2025{\natexlab{a}})Zhang, Xiang, Huang, Wei, Xi, Zhu, and Chen]{zhang2025spargeattn}
Jintao Zhang, Chendong Xiang, Haofeng Huang, Jia Wei, Haocheng Xi, Jun Zhu, and Jianfei Chen.
\newblock {SpargeAttention}: Accurate and training-free sparse attention accelerating any model inference.
\newblock In \emph{International Conference on Machine Learning (ICML)}, 2025{\natexlab{a}}.

\bibitem[Zhang et~al.(2025{\natexlab{b}})Zhang, Chen, Su, Ding, Stoica, Liu, and Zhang]{zhang2025sta}
Peiyuan Zhang, Yongqi Chen, Runlong Su, Hangliang Ding, Ion Stoica, Zhengzhong Liu, and Hao Zhang.
\newblock Fast video generation with sliding tile attention.
\newblock In \emph{International Conference on Machine Learning (ICML)}, 2025{\natexlab{b}}.

\bibitem[Zhuo et~al.(2026)Zhuo, Zheng, Guo, Wu, Zhou, and Lu]{zhuo2026streamvggt}
Dong Zhuo, Wenzhao Zheng, Jiahe Guo, Yuqi Wu, Jie Zhou, and Jiwen Lu.
\newblock Streaming visual geometry transformer.
\newblock In \emph{International Conference on Learning Representations (ICLR)}, 2026.

\end{thebibliography}
}

\maketitlesupplementary
\setcounter{section}{0}\renewcommand{\thesection}{\Alph{section}}
\setcounter{table}{0}\renewcommand{\thetable}{S\arabic{table}}\renewcommand{\theHtable}{S\arabic{table}}
\setcounter{figure}{0}\renewcommand{\thefigure}{S\arabic{figure}}\renewcommand{\theHfigure}{S\arabic{figure}}
\setcounter{equation}{0}\renewcommand{\theequation}{S\arabic{equation}}\renewcommand{\theHequation}{S\arabic{equation}}
\renewcommand{\thealgorithm}{S\arabic{algorithm}}
\renewcommand{\theHsection}{S\Alph{section}}
\renewcommand{\dbltopfraction}{0.8}
\renewcommand{\topfraction}{0.8}
\renewcommand{\floatpagefraction}{0.95}
\renewcommand{\dblfloatpagefraction}{0.95}
\setcounter{dbltopnumber}{4}
\makeatletter\setlength{\@fptop}{0pt}\setlength{\@fpsep}{10pt}\setlength{\@dblfptop}{0pt}\setlength{\@dblfpsep}{10pt}\makeatother
This supplement first describes how we classify the heads of DA3 (\cref{sec:headtypes}). It then examines the two kinds of keys that \ours keeps, the top keys it approximates (\cref{sec:moreabl}) and the coverage keys it adds to them (\cref{sec:supp-coverage}). Next, it reports peak memory (\cref{sec:mem}), gives implementation details and pseudocode (\cref{sec:impl}), and reports the full reconstruction and long-sequence results (\cref{sec:recon}). \Cref{sec:qual} shows further qualitative results.

\section{Head Types of DA3}
\label{sec:headtypes}
Observation~4 (main Sec.~\ref{sec:analysis}) describes three types of global-attention heads in DA3~\cite{lin2025depth}. We assign each head a type from where its top keys fall. We run dense DA3 on HiRoom from the DA3 benchmark and take the top 1\% of keys of each query. We locate the match of each query $q$ in every other view $\nu$ by projecting the center $\mathbf{u}_q$ of its patch with its ground-truth depth $d_q$,
\begin{equation}
\mathbf{u}_{q\nu} = \pi_\nu\big(\pi_{\nu_q}^{-1}(\mathbf{u}_q, d_q)\big),
\end{equation}
where $\pi_{\nu_q}^{-1}$ lifts a pixel of the query's view $\nu_q$ to 3D at a given depth and $\pi_\nu$ projects a 3D point into view $\nu$, both with the ground-truth intrinsics and poses. A head is an anchor head if, on average, at least half of the top keys of a query lie in the reference view. Otherwise, it is a correspondence head if, on average over queries, the top keys of a query include the patch at $\mathbf{u}_{q\nu}$ or one of its eight neighbors in at least half of the other views that see the query's 3D point. All other heads are diffuse heads. Of the 336 heads, 97 are correspondence, 43 anchor and 196 diffuse heads. These labels and the ground truth serve only our analysis. \ours uses neither, and it needs no calibration.

Main Fig.~\ref{fig:heads} (right) shows the type of every head. Correspondence heads are concentrated in the second to eighth global layers and become rare after the eleventh, while anchor heads appear mostly from the ninth global layer on. The first and last layers are almost entirely diffuse.

\section{Understanding the Top Keys}
\label{sec:moreabl}
The main paper shows that each query's attention mass concentrates in a few keys of its own, and main Sec.~\ref{sec:keysets} shows that removing them hurts DA3 most in the correspondence heads. We hypothesize that these top keys matter beyond the mass they hold and must be kept as exact keys. We examine these top keys further with the same setup, editing the dense attention of DA3~\cite{lin2025depth} on HiRoom from the DA3 benchmark in all 14 global layers (\cref{tab:topkeys}). Every edit uses each query's exact top keys under dense attention, not the per-cluster selection of \ours. For the edits of \cref{tab:topkeys} we also report the retained attention mass. It is the share of each query's dense attention mass that falls on the keys it keeps, averaged over queries, heads and layers.

\paragraph{Top keys matter beyond their mass.}
Removing each query's top keys also removes most of its attention mass. To separate the two, we compare removals of equal mass in the correspondence heads. For a query $q$, let $\omega_j$ be its dense attention weight on key $j$, so that $\sum_{j=1}^{N}\omega_j=1$, and let $\omega_{(1)}\ge \omega_{(2)}\ge\dots\ge \omega_{(N)}$ be these weights sorted in decreasing order. We split the keys where they reach half of the mass, at the smallest number of keys $\kappa$ whose weights sum to at least one half,
\begin{equation}
  \kappa = \min\Big\{n : \textstyle\sum_{r=1}^{n} \omega_{(r)} \ge \tfrac{1}{2}\Big\}.
  \label{eq:halfsplit}
\end{equation}
The $\kappa$ keys with the largest weights hold at least half of the attention mass. For 90\% of the queries, they are only 0.02\% to 1.8\% of all keys. Removing them lowers AUC@3 from 80.2 to 72.4, while removing all other keys of each query, which hold the rest of the mass, lowers it only to 77.4 (\cref{tab:halfmass}). In the correspondence heads, the top keys thus matter more than their mass alone suggests.

\begin{table}[t]
  \centering
  \small
  \setlength{\tabcolsep}{3.5pt}
  \caption{\textbf{Nearby patches cannot replace the top keys.} DA3 on HiRoom from the DA3 benchmark, with each query's exact top keys in all global layers.}
  \label{tab:topkeys}
  \resizebox{\columnwidth}{!}{%
  \begin{tabular}{@{}lccc@{}}
    \toprule
    Edit to the keys of each query & Mass & AUC@30 & AUC@3 \\
    \midrule
    All keys (dense) & 1.00 & 95.92 & 80.20 \\
    \midrule
    Keep only its top 5\% & 0.82 & 94.31 & 68.40 \\
    Keep only the 8 patches around each of them & 0.15 & 1.14 & 0.00 \\
    Replace each of them by its $3{\times}3$ mean & -- & 34.73 & 0.55 \\
    Replace each of them by its $2{\times}2$ block mean & -- & 73.32 & 16.24 \\
    \bottomrule
  \end{tabular}}
\end{table}
\begin{table}[t]
  \centering
  \small
  \caption{\textbf{Removing a query's highest-weight keys costs more than removing an equal mass spread over its other keys.} DA3 on HiRoom from the DA3 benchmark, with each query's keys split at half of its mass (\cref{eq:halfsplit}) in every correspondence head.}
  \label{tab:halfmass}
  \resizebox{\columnwidth}{!}{%
  \begin{tabular}{@{}lcc@{}}
    \toprule
    Keys removed in each correspondence head & AUC@30 & AUC@3 \\
    \midrule
    None (dense) & 95.92 & 80.20 \\
    \midrule
    Highest-weight keys, holding half of the mass & 94.08 & 72.44 \\
    All other keys, holding the other half & 95.19 & 77.37 \\
    \bottomrule
  \end{tabular}}
\end{table}
\paragraph{Top keys are precise.}
Block~\cite{wang2025faster,kim2026hess}, window and grid~\cite{sun2025avggt} sparsity attend to groups or grids of nearby keys, and token merging~\cite{shen2025fastvggt} mean-pools groups of similar keys. These methods implicitly assume that the top keys can be replaced by nearby keys or by mean-pooled keys. To test this, we take each query's top 5\% of keys under dense attention in every global layer. We then replace the top keys by their neighbors, the 8 patches around each top key in the same view, excluding patches that are top keys themselves. Attending to these patches instead of the top keys collapses the model (0.0 AUC@3, against 68.4 for the top keys). Mean-pooling each top key with its neighbors also collapses the model with a $3{\times}3$ mean and loses most of its AUC@3 with a $2{\times}2$ block mean (\cref{tab:topkeys}). The top keys must stay precise, neither diluted by mean pooling nor replaced by their neighbors. This suggests a limitation of methods that keep fixed spatial groups or mean-pooled keys.

Together, these results support our hypothesis. In the correspondence heads, the top keys matter beyond the mass they hold. They must also be kept exact. Replacing them with nearby keys collapses the model, and mean-pooling them loses most of its fine pose accuracy. Methods with a fixed key structure miss many of these top keys, while \ours approximates them for each cluster of similar queries.

\section{Understanding the Coverage Keys}
\label{sec:supp-coverage}
Coverage keys retain little attention mass, and \cref{sec:moreabl} links accuracy to the top keys, which hold most of the mass. However, main Tab.~\ref{tab:split} shows that spending half the budget on coverage keys outperforms spending it on more selected keys. We hypothesize that coverage keys estimate the combined contribution of the many non-top keys that selection drops. To test this hypothesis in the setting of \cref{sec:moreabl}, we split each query's dense output into two parts. For a query $q$, let $\ell_j = q\,k_j^\top/\sqrt{D}$ be its logit for key $j$, $\mathcal{I}$ the indices of its exact top 5\% of keys, and $\bar{\mathcal{I}}$ all other keys, the tail. The dense output is
\begin{equation}
\begin{gathered}
  o \;=\; \alpha\,o_{\text{top}} + (1-\alpha)\,o_{\text{tail}},
  \qquad
  \alpha = \frac{\sum_{j\in\mathcal{I}} e^{\ell_j}}{\sum_{j} e^{\ell_j}},\\
  o_{\text{top}} = \frac{\sum_{j\in\mathcal{I}} e^{\ell_j} v_j}{\sum_{j\in\mathcal{I}} e^{\ell_j}},
  \qquad
  o_{\text{tail}} = \frac{\sum_{j\in\bar{\mathcal{I}}} e^{\ell_j} v_j}{\sum_{j\in\bar{\mathcal{I}}} e^{\ell_j}},
\end{gathered}
\label{eq:headtail}
\end{equation}
where $\alpha$ is the mass of the top keys and $o_{\text{top}}$, $o_{\text{tail}}$ are the attention-weighted means of the values of each part. Each edit keeps the top keys exact and changes only the tail term of \cref{eq:headtail}, except for the top 10\% row (\cref{tab:coverage}).

\begin{figure*}[t]
  \centering
  \includegraphics[width=0.5\textwidth,alt={Three patch grids of one DA3 view with 17, 43 and 101 coverage patches marked in red, spread evenly over the grid by a low-discrepancy sequence.}]{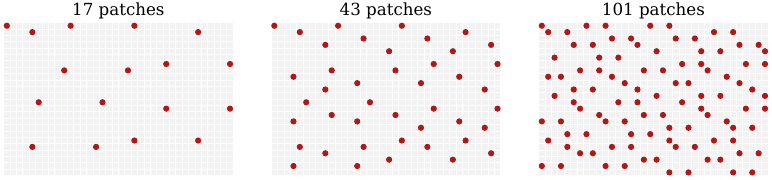}
  \caption{\textbf{A low-discrepancy sequence places any number of coverage keys spread over a view.} On a view with a grid of $h$ rows and $w$ columns of patches, keeping every $\delta$-th row and column gives only $\lceil h/\delta\rceil\lceil w/\delta\rceil$ patches. Coverage patches on one view of DA3 for three numbers of patches.}
  \label{fig:lattice}
\end{figure*}

\paragraph{Weighted coverage keys estimate the tail instead of dropping it.}
We first drop the tail and renormalize the top keys, which turns the output of \cref{eq:headtail} into $o_{\text{top}}$. The error is $(1-\alpha)(o_{\text{top}}-o_{\text{tail}})$. This error is systematic, as it shifts every query's output toward its top keys. Dropping the tail without renormalizing, which also scales the output by $\alpha$, costs even more. We then replace $o_{\text{tail}}$ by the unweighted mean of the tail values, $\sum_{j\in\bar{\mathcal{I}}} v_j \big/ |\bar{\mathcal{I}}|$, at its true mass $1-\alpha$. This mean ignores the attention weights within the tail, yet it restores dense accuracy (main Tab.~\ref{tab:keysets}). The model thus needs only the tail's mass and an estimate of its values, not how the attention is spread over the tail keys. Weighted coverage keys estimate both from a sample of the tail. Using the coverage keys in the tail, $\Sset\cap\bar{\mathcal{I}}$, the estimate of $o_{\text{tail}}$ is
\begin{equation}
  \hat o_{\text{tail}} \;=\; \frac{\sum_{j\in\Sset\cap\bar{\mathcal{I}}} e^{\ell_j} v_j}{\sum_{j\in\Sset\cap\bar{\mathcal{I}}} e^{\ell_j}},
  \label{eq:tailest}
\end{equation}
the attention output restricted to these keys. In the softmax, each of these keys counts only once, but it stands for $\tilde\beta = |\bar{\mathcal{I}}|/|\Sset\cap\bar{\mathcal{I}}|$ tail keys. In this edit, $\tilde\beta$ plays the role of $\beta$ (main Sec.~\ref{sec:coverage}). Adding $\log\tilde\beta$ to the score of each coverage key estimates the tail's mass. With each query's exact top 5\% of keys, these weighted coverage keys restore dense accuracy (main Tab.~\ref{tab:keysets}). Selection keeps the top keys exact, so the coverage keys only have to sample the tail, whose weights are small and spread over many keys. We place the coverage keys evenly so that this sample spreads over every view (\cref{fig:lattice}).

\begin{table}[t]
  \centering\small\setlength{\tabcolsep}{3.5pt}
  \resizebox{\columnwidth}{!}{%
  \begin{tabular}{@{}lccc@{}}
    \toprule
    Keys of each query & Mass & AUC@30 & AUC@3 \\
    \midrule
    All keys (dense) & 1.00 & 95.92 & 80.20 \\
    \midrule
    Top 5\%, tail dropped without renormalizing & 0.82 & 93.22 & 61.17 \\
    Top 10\% & 0.89 & 94.93 & 72.50 \\
    Top 5\% + 5\% coverage keys, unweighted & 0.83 & 94.99 & 74.37 \\
    \midrule
    Top 5\% + tail mean only in correspondence heads & 0.82 & 94.29 & 68.49 \\
    Top 5\% + tail mean only in anchor heads & 0.82 & 94.16 & 67.09 \\
    Top 5\% + tail mean only in diffuse heads & 0.82 & 96.23 & 81.22 \\
    \bottomrule
  \end{tabular}}
  \caption{\textbf{The diffuse heads depend on an estimate of each query's tail.} DA3 on HiRoom with each query's exact top keys. Without renormalizing, dropping the tail gives lower AUC@3 than the 68.4 of main Tab.~\ref{tab:keysets}, and more top keys recover less than unweighted coverage keys. The tail mean restores dense accuracy when added only in the diffuse heads.}
  \label{tab:coverage}
\end{table}
\begin{figure}[t]
  \centering
  \includegraphics[width=\columnwidth,alt={Histogram over queries of estimated tail mass divided by exact tail mass on a log axis, with and without filtering missed top keys; filtering cuts the share overestimated by more than 2x from 60 to 23 percent.}]{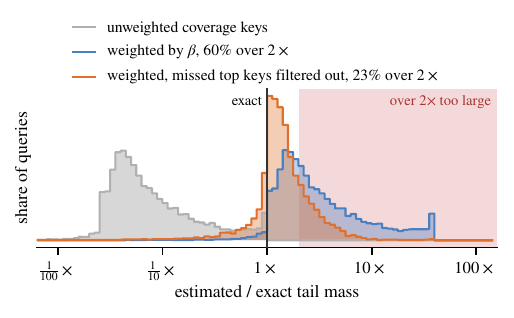}
  \caption{\textbf{Filtering out missed top keys cuts the share of queries whose tail mass is overestimated by more than $2\times$ from 60\% to 23\%.} Histogram over queries of the estimated tail mass divided by the exact tail mass, on a log axis. $1\times$ is exact, and shaded ratios are more than $2\times$ too large. 64 queries in every head of 7 global layers of \ours-DA3 on HiRoom at a 5\% budget.}
  \label{fig:tailmass}
\end{figure}
\begin{table}[t]
  \centering
  \small
  \caption{\textbf{Filtering out missed top keys is essential for weighted coverage keys.} \ours-DA3 on HiRoom at a 5\% key budget, where weighting all coverage keys gives 69.1 AUC@3. Change in pose accuracy when the coverage keys above the mean selected weight are not weighted.}
  \label{tab:spike}
  \resizebox{\columnwidth}{!}{%
  \begin{tabular}{@{}lcc@{}}
    \toprule
    Coverage keys & $\Delta$AUC@30 & $\Delta$AUC@3 \\
    \midrule
    Weighted, with missed top keys filtered out & $+$0.9 & $+$9.0 \\
    \bottomrule
  \end{tabular}}
\end{table}

\paragraph{Filtering out missed top keys keeps the tail estimate accurate.}
Per-cluster selection can still miss some of a query's top keys, which then fall among its coverage keys. Weighting such a key by $\beta$ counts its large weight $\beta$ times and overestimates the tail's mass. For each query, \ours therefore treats a coverage key as a missed top key if its attention weight is larger than the query's mean attention weight on its selected keys. \ours does not add $\log\beta$ to the score of such a key (\cref{alg:asap3r}). We measure how well coverage keys estimate the tail's mass with \ours-DA3 on HiRoom at a 5\% budget. For each query, the exact tail mass is the attention mass of all keys outside its cluster's selected keys. The estimated tail mass is the attention mass of its coverage keys, with each weighted coverage key counted $\beta$ times. \Cref{fig:tailmass} shows, for many queries, the ratio
\begin{equation}
  \frac{\text{estimated tail mass}}{\text{exact tail mass}},
\end{equation}
which is $1\times$ when the estimate is exact. Unweighted coverage keys miss most of the tail mass. Weighting every coverage key by $\beta$ overshoots it, as the missed top keys among the coverage keys are counted $\beta$ times. Filtering them out lowers the share of estimates that are more than $2\times$ too large from 60\% to 23\% and raises AUC@3 by 9.0 points (\cref{tab:spike}). All other results of \ours in the main paper and in this supplement use this filter. For the missed top keys, the offset $\mu$ of main Eq.~\eqref{eq:ours} is thus $0$ rather than $\log\beta$.

Together, these results support our hypothesis. Attention over the selected keys is exact for the top keys they contain. Weighted coverage keys estimate the rest of each query's attention, provided that missed top keys are left unweighted. Coverage keys matter most in the diffuse heads. This is consistent with \ours outperforming selection alone at the same budget (main Tab.~\ref{tab:split}).

\paragraph{Comparison with improved clustered attention.}
Improved clustered attention~\cite{vyas2020fast}, proposed for speech and language models, is another way to estimate the tail. It clusters the queries and spends the whole budget on the top keys of each cluster's centroid. It then estimates the tail of every query with the attention of its cluster's centroid. This tail is shared by all queries of the cluster, which assumes that queries close to their centroid attend alike. We emphasize that query clustering itself is not our contribution. Our contribution is the analysis of multi-view global attention in geometric foundation models (main Sec.~\ref{sec:analysis}) and a method based on it, which selects individual top keys for each query cluster and estimates each query's tail with weighted coverage keys. We reimplement improved clustered attention with the same query clustering and kernels as \ours and compare both on DA3 at the 10\% ablation budget, on Co3D-v2~\cite{reizenstein2021common}, HiRoom~\cite{lin2025depth} and DTU~\cite{aanaes2016large} (\cref{tab:iclust}). \ours is more accurate on all three datasets. Improved clustered attention is also slower, since the attention of its centroids covers all keys and values in every layer. At 512 views and a 10\% budget, in the latency setup of the main paper, each global attention layer takes 29\% longer than with \ours.

\begin{table}[t]
\centering
\caption{\textbf{\ours is more accurate than improved clustered attention at the same budget.} DA3 at a 10\% key budget. Pose AUC@30 and AUC@3. We abbreviate improved clustered attention as i-clustered.}
\label{tab:iclust}
\setlength{\tabcolsep}{2.4pt}
\footnotesize
\begin{tabular}{@{}lcccccc@{}}
\toprule
& \multicolumn{2}{c}{Co3D-v2} & \multicolumn{2}{c}{HiRoom} & \multicolumn{2}{c}{DTU} \\
\cmidrule(lr){2-3} \cmidrule(lr){4-5} \cmidrule(lr){6-7}
\textbf{Method} & @30$^\uparrow$ & @3$^\uparrow$ & @30$^\uparrow$ & @3$^\uparrow$ & @30$^\uparrow$ & @3$^\uparrow$ \\
\midrule
i-clustered~\cite{vyas2020fast} & 90.43 & 47.73 & 95.37 & 77.52 & 99.03 & 90.49 \\
\textbf{\ours} & \textbf{91.03} & \textbf{52.67} & \textbf{95.59} & \textbf{79.56} & \textbf{99.31} & \textbf{93.23} \\
\bottomrule
\end{tabular}
\end{table}

\section{Peak Memory}
\label{sec:mem}
\begin{table}[H]
\centering
\caption{\textbf{Our method stays within 0.2\,GB of dense attention and uses less memory than SAF3R.} Peak memory in GB for a single forward pass with 512 views on 7-Scenes \emph{chess}.}
\label{tab:peak memory}
\setlength{\tabcolsep}{4pt}
\small
{
\begin{tabular}{@{}lcc@{}}
\toprule
\textbf{Method} & DA3 & VGGT-$\Omega$ \\
\midrule
\rowcolor{gray!10} Dense & 68.0 & 48.2 \\
FastVGGT~\cite{shen2025fastvggt} & 68.0 & 49.0 \\
AVGGT~\cite{sun2025avggt} & 68.0 & 48.2 \\
SAF3R~\cite{deng2026saf3r} & 76.2 & 52.5 \\
\textbf{\ours} (25\%) & 68.2 & 48.2 \\
\textbf{\ours} (10\%) & 68.0 & 48.2 \\
\textbf{\ours} (5\%) & 68.0 & 48.2 \\
\bottomrule
\end{tabular}}
\end{table}

Selection stores only one score row per query cluster, never an $N{\times}N$ matrix, so its peak memory stays close to dense attention. \Cref{tab:peak memory} reports peak GPU memory for one forward pass at 512 views. \ours stays within 0.2\,GB of dense attention on both backbones and needs less memory than SAF3R on both DA3 (68.0 to 68.2 against 76.2\,GB) and \vggto (48.2 against 52.5\,GB). We attribute the higher memory of SAF3R~\cite{deng2026saf3r} to caching the DINO features of every view for its DINO top-$k$ heads.

\section{Implementation}
\label{sec:impl}

\Cref{alg:asap3r} summarizes our implementation of one global attention layer. It runs two sparse attention calls in sequence. Before the first call, we cluster the queries and rank the keys with each cluster centroid. The first call attends each query to the selected keys of its cluster and runs a Triton~\cite{tillet2019triton} kernel that gathers each cluster's selected keys and values directly into on-chip memory. The second attends each query to the shared coverage keys in a single fused call. This order lets us filter out missed top keys at no extra cost. The first call already returns the log-sum-exp $\lambda_{\Tset_g}$ of each query's selected scores, which gives the log of its mean selected weight, $\tau_i = \lambda_{\Tset_g,i} - \log|\Tset_g|$. The second call compares each coverage score with $\tau_i$ as it computes it and adds $\log\beta$ only to the scores below it, so the filter needs no extra pass over the keys. Both calls return their outputs $o_\Sset,o_{\Tset_g}$ and the log-sum-exp $\lambda_\Sset,\lambda_{\Tset_g}$ of their scores, and the final step combines them with main Eq.~\eqref{eq:merge} into a single softmax over $\Sset\cup\Tset_g$, as in main Eq.~\eqref{eq:ours} with the missed top keys left unweighted. Our kernel fuses this combination into the coverage call. \Cref{tab:attn breakdown} breaks down the latency of one global attention layer.

\begin{table}[!htb]
\centering\renewcommand{\arraystretch}{0.85}
\caption{\textbf{Our overhead stays small at every budget.} Share of the latency of one global attention layer of DA3 at 512 views on 7-Scenes \emph{chess}, averaged over the global layers. Attention covers the selected and the weighted coverage keys, and combining the two outputs, which our kernel fuses into the coverage call. The overhead covers query clustering, key selection and preparing the key indices.}
\label{tab:attn breakdown}
\footnotesize\setlength{\tabcolsep}{4pt}
\resizebox{\columnwidth}{!}{%
\begin{tabular}{@{}llrrr@{}}
\toprule
& & \multicolumn{3}{c}{\% of the layer at a budget of} \\
\cmidrule(l){3-5}
\textbf{Stage} & \textbf{What it does} & 25\% & 10\% & 5\% \\
\midrule
attention & attend over $\Sset\cup\Tset_g$ & 96.8 & 93.0 & 87.7 \\
$k$-means & cluster queries, score keys & 3.0 & 6.6 & 11.8 \\
top-$k$ & pick $\Tset_g$ per cluster & 0.0 & 0.0 & 0.1 \\
indexing & prepare the key indices & 0.2 & 0.3 & 0.4 \\
\midrule
\emph{overhead} & $k$-means $+$ top-$k$ $+$ indexing & 3.2 & 7.0 & 12.3 \\
\bottomrule
\end{tabular}}
\end{table}

\begin{algorithm}[!htb]
\caption{\textbf{\ours replaces each global attention layer with two sparse attention calls and an exact merge.}}
\label{alg:asap3r}
\small
\begin{algorithmic}[1]
\REQUIRE queries, keys, values $Q,K,V\in\mathbb{R}^{H\times N\times D}$, key budget $b$, split $f$, $G$ clusters, $\beta$ (main Sec.~\ref{sec:coverage})
\STATE $n_t \leftarrow fbN$ \COMMENT{selected keys per cluster}
\STATE $\Sset \leftarrow$ coverage keys: $p$ evenly spaced patches per view
\STATE $a \leftarrow \textsc{KMeans}(Q, G, 2)$ \COMMENT{cluster $a_i$ of each query, two iterations}
\FOR{each cluster $g$}
  \STATE $c_g \leftarrow \operatorname{mean}\{\,q_i : a_i = g\,\}$ \COMMENT{cluster centroid}
  \STATE $s_g \leftarrow c_g\,K^\top$, then $s_{g,j} \leftarrow -\infty$ for $j\in\Sset$
  \STATE $\Tset_g \leftarrow \operatorname{top\text{-}}n_t(s_g)$ \COMMENT{individual keys outside $\Sset$}
\ENDFOR
\FOR{each query block of a single cluster $g$ \textbf{in parallel}}
  \STATE gather $K_{\Tset_g}, V_{\Tset_g}$ into on-chip memory \COMMENT{Triton kernel}
  \STATE $o_{\Tset_g}, \lambda_{\Tset_g} \leftarrow$ attention of the block over the gathered keys
\ENDFOR
\STATE $\tau_i \leftarrow \lambda_{\Tset_g,i} - \log|\Tset_g|$ \COMMENT{log of the mean selected weight}
\STATE $o_\Sset, \lambda_\Sset \leftarrow$ attention over $K_\Sset, V_\Sset$, adding $\log\beta$ to the coverage scores below $\tau_i$ \COMMENT{one fused kernel}
\STATE $\lambda_{\max} \leftarrow \max(\lambda_\Sset, \lambda_{\Tset_g})$, \quad $w_\Sset \leftarrow e^{\lambda_\Sset-\lambda_{\max}}$, \quad $w_{\Tset_g} \leftarrow e^{\lambda_{\Tset_g}-\lambda_{\max}}$
\STATE \textbf{return} $o = (w_\Sset\, o_\Sset + w_{\Tset_g}\, o_{\Tset_g})/(w_\Sset + w_{\Tset_g})$ \COMMENT{main Eq.~\eqref{eq:merge}}
\end{algorithmic}
\end{algorithm}
\paragraph{Coverage keys.} The coverage set depends only on the token layout, never on content. Every view contributes the same $p$ evenly spaced patches, with $p$ set by the coverage share $(1{-}f)bN$ of the budget. The coverage set must place $p$ evenly spaced patches on a view's grid for any $p$. A stride fits only some counts (\cref{fig:lattice}). We place the $r$-th patch at the fractions $\{r\gamma_1\}$ down and $\{r\gamma_2\}$ across the grid, where $\{\cdot\}$ denotes the fractional part and $\gamma_1,\gamma_2$ are fixed irrational numbers, so the patches spread over the grid for any $p$.

\section{Full Reconstruction and Long-Sequence Results}
\label{sec:recon}
\begin{table*}[t]
\centering\renewcommand{\arraystretch}{0.85}
\caption{\textbf{Our speedup grows with the number of views while pose stays close to dense attention.} Pose and reconstruction on ScanNet-50 at 300 and 700 views (500 views in main Tab.~\ref{tab:ours cmp dense}), on one H100 GPU, with images resized to 504 pixels (long side) for DA3 and 518 pixels wide for \vggto. ATE and RPE-T are in meters, ARE and RPE-R in degrees.}
\label{tab:dense full}
\setlength{\tabcolsep}{2.5pt}
\footnotesize
\begin{tabular}{@{} l *{10}{c} @{}}
\toprule
\multirow{2}{*}{\textbf{Method}} &
\multicolumn{5}{c}{\textbf{300 Views}} &
\multicolumn{5}{c@{}}{\textbf{700 Views}} \\
\cmidrule(lr){2-6} \cmidrule(l){7-11}
& ATE$^\downarrow$ & ARE$^\downarrow$ & RPE-T/R$^\downarrow$ & CD$^\downarrow$ & Spd.$^\uparrow$ & ATE$^\downarrow$ & ARE$^\downarrow$ & RPE-T/R$^\downarrow$ & CD$^\downarrow$ & Spd.$^\uparrow$ \\
\midrule
\rowcolor{gray!10} DA3~\cite{lin2025depth} & 0.13 & 3.68 & 0.02/0.82 & 0.40 & 1.0$\times$ & OOM & OOM & OOM & OOM & OOM \\
FastDA3~\cite{shen2025fastvggt} & 0.13 & 3.77 & 0.02/1.00 & 0.40 & 2.7$\times$ & OOM & OOM & OOM & OOM & OOM \\
ADA3~\cite{sun2025avggt} & 0.35 & 12.43 & 0.11/7.34 & 0.43 & 3.2$\times$ & OOM & OOM & OOM & OOM & OOM \\
SAF3R-DA3~\cite{deng2026saf3r} & 0.15 & 5.19 & 0.03/1.40 & 0.40 & 3.3$\times$ & OOM & OOM & OOM & OOM & OOM \\
\ifshowhess HeSS-DA3~\cite{kim2026hess} & 0.13 & 3.78 & 0.02/0.97 & 0.40 & 2.3$\times$ & OOM & OOM & OOM & OOM & OOM \\ \fi
\textbf{\ours}-DA3 (25\%) & 0.13 & 3.80 & 0.02/1.06 & 0.40 & 2.6$\times$ & OOM & OOM & OOM & OOM & OOM \\
\textbf{\ours}-DA3 (10\%) & 0.13 & 3.82 & 0.02/1.10 & 0.40 & 3.7$\times$ & OOM & OOM & OOM & OOM & OOM \\
\textbf{\ours}-DA3 (5\%) & 0.13 & 3.66 & 0.02/0.70 & 0.39 & 4.5$\times$ & OOM & OOM & OOM & OOM & OOM \\
\midrule
\rowcolor{gray!10} VGGT-$\Omega$~\cite{wang2026vggto} & 0.13 & 3.68 & 0.03/0.73 & 0.55 & 1.0$\times$ & 0.13 & 3.72 & 0.02/0.52 & 0.57 & 1.0$\times$ \\
Fast-$\Omega$~\cite{shen2025fastvggt} & 0.13 & 3.61 & 0.03/0.64 & 0.55 & 2.8$\times$ & 0.13 & 3.66 & 0.02/0.48 & 0.56 & 3.6$\times$ \\
A-$\Omega$~\cite{sun2025avggt} & 0.17 & 4.05 & 0.04/0.96 & 0.54 & 3.4$\times$ & 0.18 & 4.57 & 0.04/0.97 & 0.54 & 4.5$\times$ \\
SAF3R-$\Omega$~\cite{deng2026saf3r} & 0.13 & 3.66 & 0.03/0.63 & 0.54 & 3.3$\times$ & 0.13 & 3.73 & 0.02/0.52 & 0.54 & 4.2$\times$ \\
Sparse-$\Omega$~\cite{wang2025faster} & 0.15 & 3.97 & 0.03/0.68 & 0.55 & 2.4$\times$ & 0.16 & 4.07 & 0.02/0.58 & 0.56 & 2.8$\times$ \\
\textbf{\ours}-$\Omega$ (25\%) & 0.13 & 3.67 & 0.03/0.65 & 0.54 & 3.0$\times$ & 0.13 & 3.72 & 0.02/0.49 & 0.55 & 4.1$\times$ \\
\textbf{\ours}-$\Omega$ (10\%) & 0.13 & 3.67 & 0.03/0.64 & 0.55 & 3.8$\times$ & 0.13 & 3.72 & 0.02/0.51 & 0.56 & 6.7$\times$ \\
\textbf{\ours}-$\Omega$ (5\%) & 0.13 & 3.66 & 0.03/0.64 & 0.55 & 4.3$\times$ & 0.14 & 3.70 & 0.02/0.50 & 0.56 & 8.5$\times$ \\
\bottomrule
\end{tabular}
\end{table*}

\begin{table}[t]
\centering\renewcommand{\arraystretch}{0.85}
\caption{\textbf{Our method is competitive with other sparse methods on accuracy and completeness.} Reconstruction quality with 10 to 128 input views per scene, measured by accuracy (Acc.) and completeness (Comp.) as in SAF3R~\cite{deng2026saf3r}, the two parts of the Chamfer distance in main Tab.~\ref{tab:ours cmp sparse pose}. Both are distances, so lower is better. Cell colors mark the {\setlength{\fboxsep}{1pt}\colorbox{red!25}{first}, \colorbox{orange!25}{second} and \colorbox{yellow!30}{third}} best sparse method.}
\label{tab:ours cmp sparse pcd}
\setlength{\tabcolsep}{3pt}
\resizebox{\columnwidth}{!}{
\begin{tabular}{@{}l*{8}{c}@{}}
\toprule
\multirow{2}{*}{\textbf{Method}} &
\multicolumn{2}{c}{\textbf{7-Scenes}~\cite{shotton2013scene}} &
\multicolumn{2}{c}{\textbf{ETH3D}~\cite{schops2017multi}} &
\multicolumn{2}{c}{\textbf{ScanNet++}~\cite{yeshwanth2023scannet}} &
\multicolumn{2}{c}{\textbf{HiRoom}~\cite{lin2025depth}} \\
\cmidrule(lr){2-3} \cmidrule(lr){4-5} \cmidrule(lr){6-7} \cmidrule(lr){8-9}
& Acc.$^\downarrow$ & Comp.$^\downarrow$ & Acc.$^\downarrow$ & Comp.$^\downarrow$ & Acc.$^\downarrow$ & Comp.$^\downarrow$ & Acc.$^\downarrow$ & Comp.$^\downarrow$ \\
\midrule
\rowcolor{gray!10} DA3~\cite{lin2025depth} & 0.119 & 0.128 & 0.237 & 0.667 & 0.035 & 0.080 & 0.048 & 0.044 \\
FastDA3~\cite{shen2025fastvggt} & \rkthree{0.123} & 0.145 & 0.290 & \rktwo{0.711} & \rkone{0.034} & 0.082 & 0.060 & 0.060 \\
ADA3~\cite{sun2025avggt} & \rkone{0.120} & 0.144 & 0.792 & 1.727 & 0.172 & 0.193 & 0.163 & 0.097 \\
SAF3R-DA3~\cite{deng2026saf3r} & \rkone{0.120} & 0.150 & 0.281 & \rkone{0.666} & 0.057 & 0.090 & \rktwo{0.053} & 0.048 \\
\ifshowhess HeSS-DA3~\cite{kim2026hess} & 0.135 & \rkthree{0.130} & 0.248 & 0.759 & 0.041 & 0.082 & 0.060 & 0.057 \\ \fi
\textbf{\ours}-DA3 (25\%) & 0.133 & \rkone{0.128} & \rkone{0.199} & 0.746 & \rktwo{0.037} & \rkone{0.081} & \rkone{0.052} & \rkone{0.045} \\
\textbf{\ours}-DA3 (10\%) & 0.138 & \rkone{0.128} & \rkthree{0.212} & \rkthree{0.720} & 0.038 & \rkone{0.081} & \rktwo{0.053} & \rkone{0.045} \\
\textbf{\ours}-DA3 (5\%) & 0.138 & 0.132 & \rktwo{0.202} & 0.722 & \rktwo{0.037} & \rkone{0.081} & \rktwo{0.053} & \rkthree{0.046} \\
\midrule
\rowcolor{gray!10} VGGT-$\Omega$~\cite{wang2026vggto} & 0.108 & 0.086 & 0.186 & 0.743 & 0.083 & 0.089 & 0.023 & 0.020 \\
Fast-$\Omega$~\cite{shen2025fastvggt} & \rkthree{0.097} & 0.090 & 0.199 & \rkthree{0.759} & 0.070 & 0.089 & \rkthree{0.033} & \rkthree{0.032} \\
A-$\Omega$~\cite{sun2025avggt} & 0.108 & 0.088 & 0.252 & 0.804 & 0.085 & 0.089 & 0.038 & 0.037 \\
SAF3R-$\Omega$~\cite{deng2026saf3r} & \rkone{0.095} & 0.086 & 0.228 & 0.783 & 0.074 & 0.089 & 0.036 & 0.037 \\
Sparse-$\Omega$~\cite{wang2025faster} & 0.098 & 0.089 & 0.223 & 0.777 & 0.071 & 0.089 & 0.055 & 0.057 \\
\textbf{\ours}-$\Omega$ (25\%) & \rktwo{0.096} & \rktwo{0.084} & \rkthree{0.197} & 0.761 & \rkthree{0.063} & \rkone{0.086} & \rkone{0.024} & \rkone{0.022} \\
\textbf{\ours}-$\Omega$ (10\%) & \rkthree{0.097} & \rkthree{0.085} & \rktwo{0.193} & \rkone{0.752} & \rktwo{0.062} & \rkone{0.086} & \rktwo{0.030} & \rktwo{0.028} \\
\textbf{\ours}-$\Omega$ (5\%) & 0.100 & \rkone{0.083} & \rkone{0.177} & \rktwo{0.755} & \rkone{0.059} & \rkthree{0.087} & 0.036 & 0.035 \\
\bottomrule
\end{tabular}
}
\end{table}

\Cref{tab:ours cmp sparse pcd} splits the Chamfer distance of main Tab.~\ref{tab:ours cmp sparse pose} into accuracy and completeness.

\Cref{tab:dense full} extends main Tab.~\ref{tab:ours cmp dense} to ScanNet-50~\cite{dai2017scannet} at 300 and 700 views. At 700 views every DA3 method runs out of memory, while dense \vggto still fits on one GPU. The speedup of \ours grows with the number of views. At a 5\% budget, \ours-$\Omega$ runs 4.3$\times$ faster than dense \vggto at 300 views and 8.5$\times$ faster at 700 views, while staying within 0.01 ATE of it. At 700 views, \ours-$\Omega$ at a 10\% budget runs 6.7$\times$ faster than dense, against 4.5$\times$ for the fastest prior sparse method, A-$\Omega$, whose ATE rises to 0.18.

\section{Qualitative Results}
\label{sec:qual}

\begin{figure}[t]
  \centering
  \setlength{\tabcolsep}{1pt}
  \begin{tabular}{cc}
  {\small Input views} & {\small Dense DA3} \\
  \includegraphics[width=0.49\linewidth,alt={Input views of the Tanks and Temples Courthouse.}]{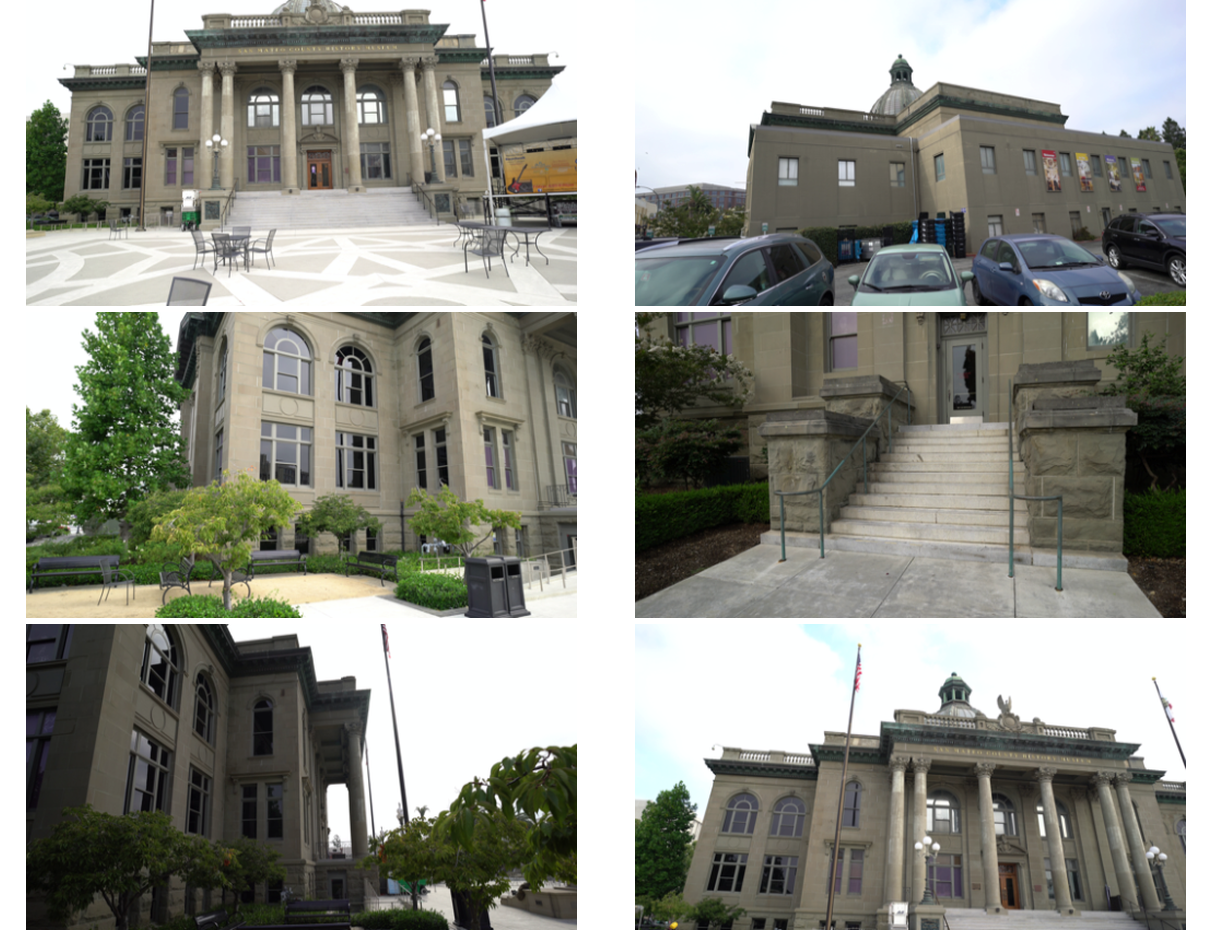} & \includegraphics[width=0.49\linewidth,alt={Dense DA3 reconstruction of the Courthouse.}]{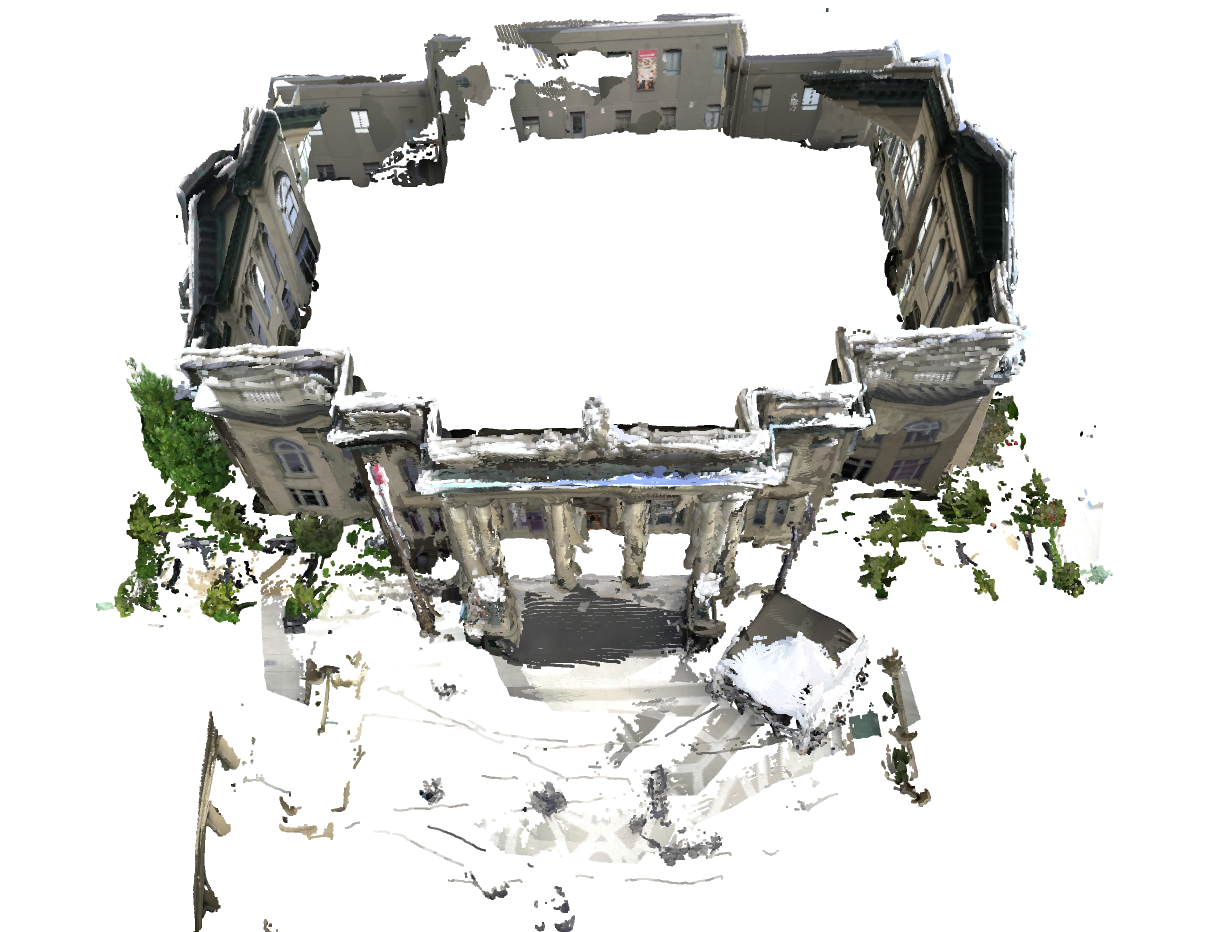} \\[2pt]
  {\small FastDA3} & {\small\textbf{\ours-DA3 5\%}} \\
  \includegraphics[width=0.49\linewidth,alt={FastDA3 reconstruction of the Courthouse, with misregistered side-facade views folding the left wing into the courtyard (circled).}]{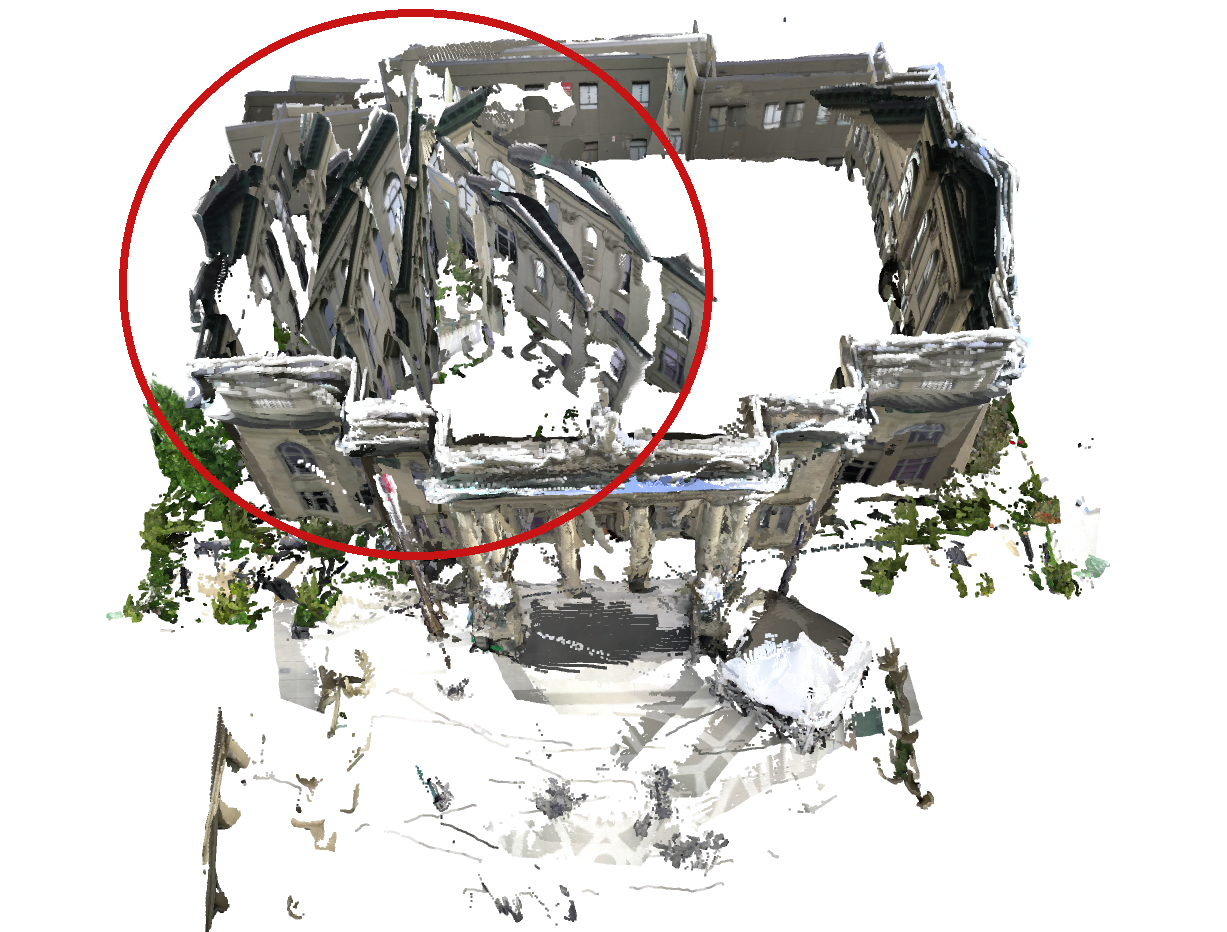} & \includegraphics[width=0.49\linewidth,alt={ASAP-3R DA3 reconstruction of the Courthouse at a 5 percent budget, matching dense DA3.}]{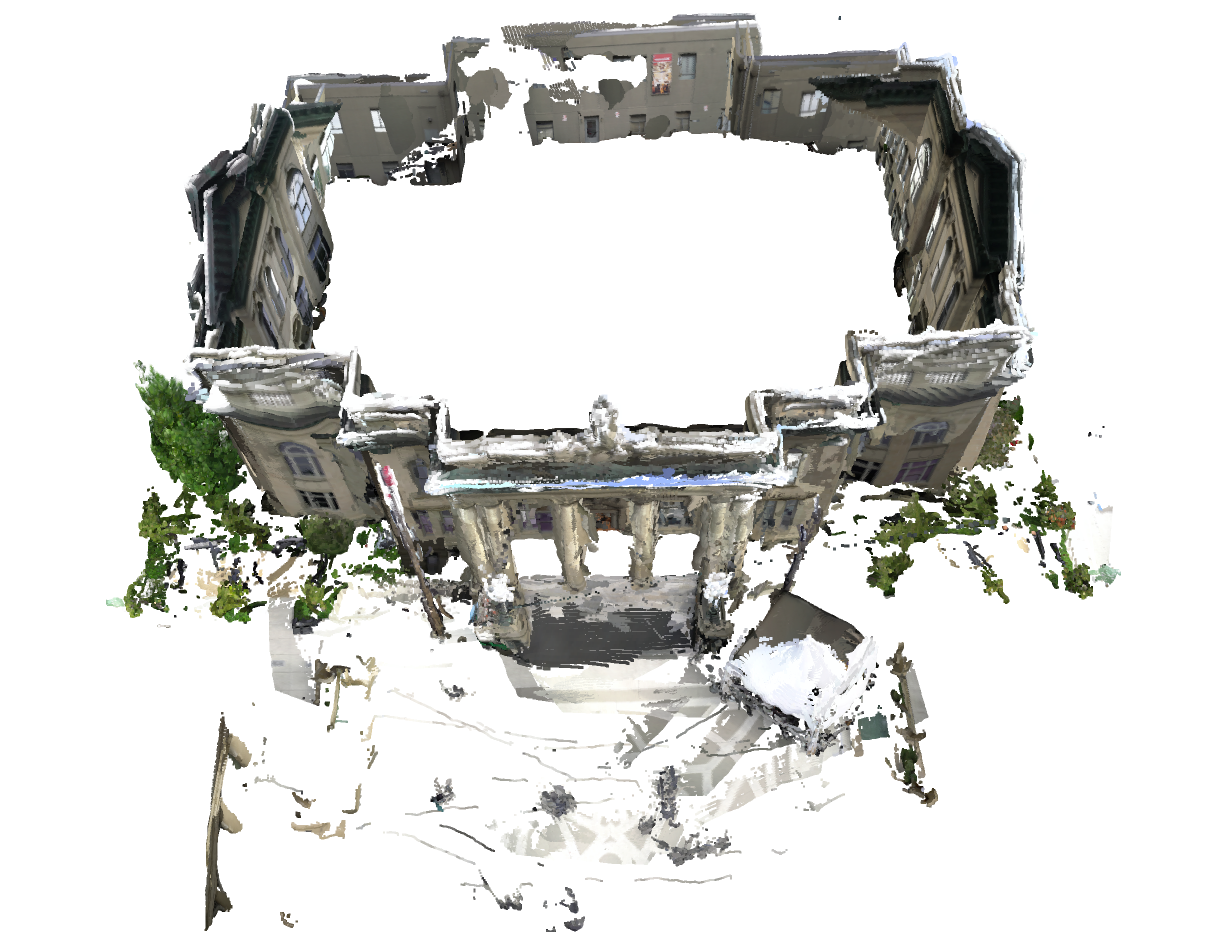}
  \end{tabular}
  \caption{\textbf{Our method maintains the quality of dense DA3, while FastDA3 distorts the scene (circled).} Tanks and Temples Courthouse. FastDA3 misregisters several side-facade views, folding the left wing into the courtyard.}
  \label{fig:qual}
\end{figure}

\begin{figure*}[t]
  \centering
  \begin{minipage}{\textwidth}\centering
  \makebox[\linewidth]{\makebox[0.25\linewidth]{\small Input views}\makebox[0.25\linewidth]{\small Dense DA3}\makebox[0.25\linewidth]{\small FastDA3}\makebox[0.25\linewidth]{\small\textbf{\ours-DA3 5\%}}}\\[1pt]
  \includegraphics[width=\linewidth,alt={Reconstructions of the Tanks and Temples Church by dense DA3, FastDA3 and ASAP-3R at a 5 percent budget; FastDA3 shows a spurious arched wall across the nave (circled).}]{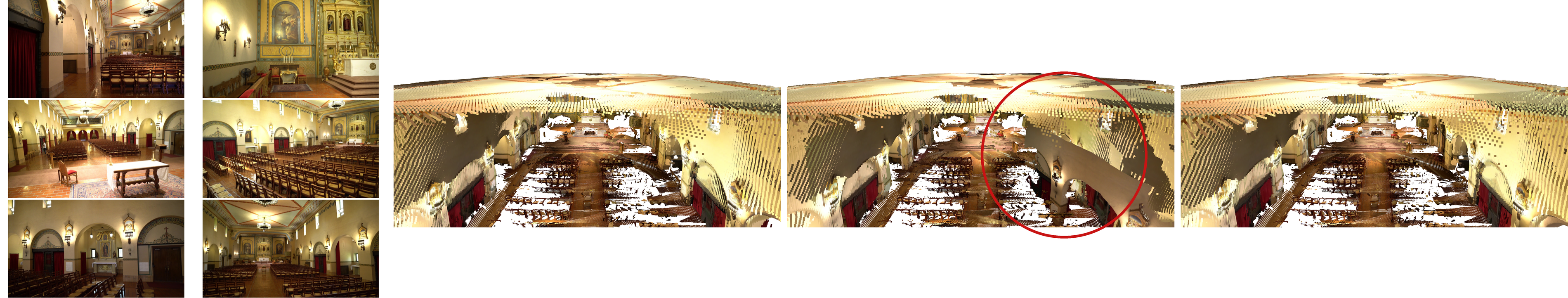}
  \end{minipage}
  \caption{\textbf{Our method at a 5\% budget reproduces dense DA3 on Church, while FastDA3 adds a spurious wall across the nave (circled).} Tanks and Temples Church. FastDA3 misregisters several views, whose points form the arched wall.}
  \label{fig:qual church}
\end{figure*}

On Tanks and Temples~\cite{knapitsch2017tanks} Courthouse and Church (\cref{fig:qual,fig:qual church}), \ours at a 5\% budget reproduces the dense reconstruction of DA3, while FastDA3 misregisters several views. On Courthouse, these views fold the left wing into the courtyard. On Church, their points form a spurious wall across the nave.

\begin{figure*}[t]
  \centering
  \begin{minipage}{\textwidth}\centering
  \makebox[\linewidth]{\makebox[0.2\linewidth]{\small Input views}\makebox[0.2\linewidth]{\small Dense DA3}\makebox[0.2\linewidth]{\small\textbf{\ours-DA3 25\%}}\makebox[0.2\linewidth]{\small\textbf{\ours-DA3 10\%}}\makebox[0.2\linewidth]{\small\textbf{\ours-DA3 5\%}}}\\[1pt]
  \includegraphics[width=\linewidth,alt={Reconstructions of the Tanks and Temples Truck by dense DA3 and by ASAP-3R at budgets from 25 down to 5 percent, visually indistinguishable.}]{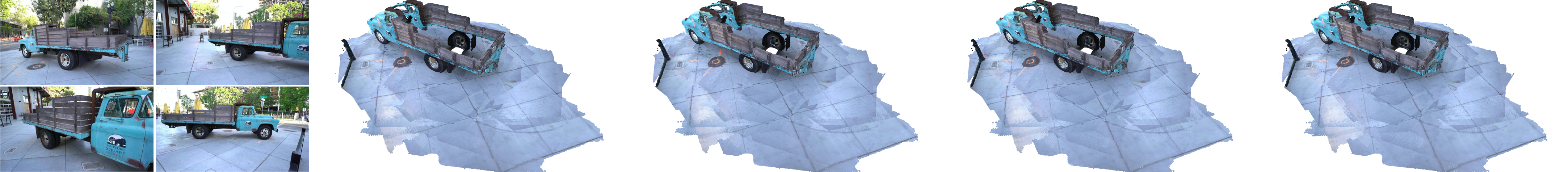}\\[3pt]
  \includegraphics[width=\linewidth,alt={Reconstructions of the Mip-NeRF 360 Room by dense DA3 and by ASAP-3R at budgets from 25 down to 5 percent, visually indistinguishable.}]{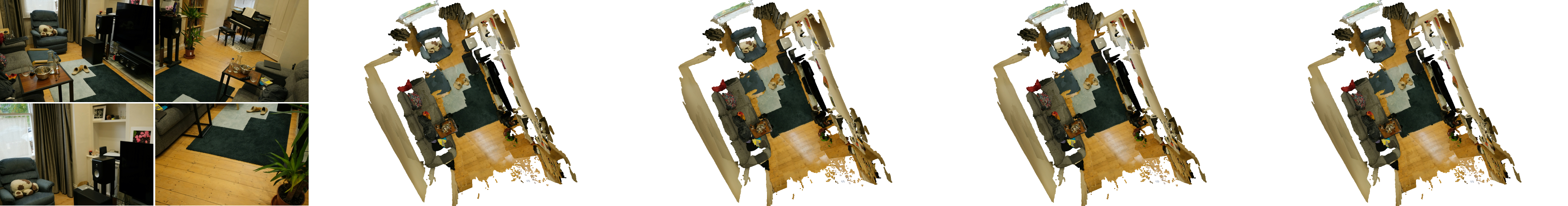}
  \end{minipage}
  \caption{\textbf{Our method at a 5\% budget is visually indistinguishable from dense DA3 on static scenes.} Tanks and Temples~\cite{knapitsch2017tanks} Truck and Mip-NeRF~360~\cite{barron2022mipnerf360} Room.}
  \label{fig:qual static}
\end{figure*}

On static scenes with many overlapping views, Tanks and Temples Truck and Mip-NeRF~360~\cite{barron2022mipnerf360} Room (\cref{fig:qual static}), \ours stays visually indistinguishable from dense DA3 from 25\% down to 5\% of the keys.

\begin{figure*}[t]

  \centering
  \begin{minipage}{\textwidth}\centering
  \makebox[\linewidth]{\makebox[0.2\linewidth]{\small Input views}\makebox[0.2\linewidth]{\small Dense VGGT-$\Omega$}\makebox[0.2\linewidth]{\small\textbf{\ours-$\Omega$ 25\%}}\makebox[0.2\linewidth]{\small\textbf{\ours-$\Omega$ 10\%}}\makebox[0.2\linewidth]{\small\textbf{\ours-$\Omega$ 5\%}}}\\[1pt]
  \includegraphics[width=\linewidth,alt={Reconstructions of DAVIS horsejump-high from 50 unordered frames by dense VGGT-Omega and by ASAP-3R down to a 5 percent budget.}]{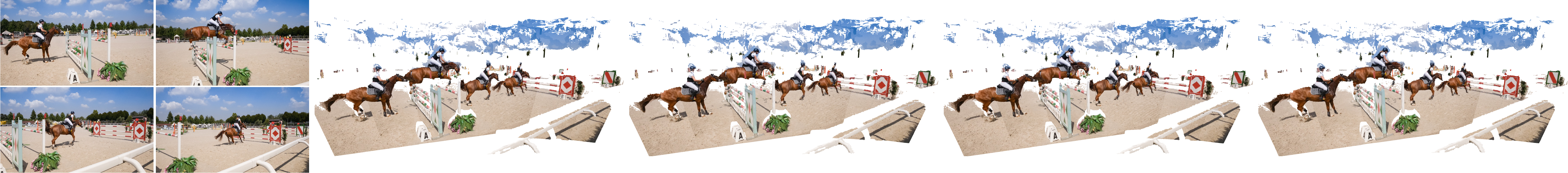}\\[3pt]
  \includegraphics[width=\linewidth,alt={Reconstructions of DAVIS lucia from 50 unordered frames by dense VGGT-Omega and by ASAP-3R down to a 5 percent budget.}]{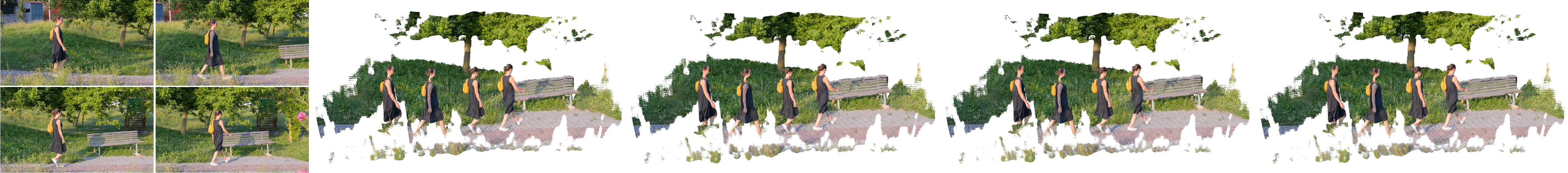}
  \end{minipage}
  \caption{\textbf{Our method stays close to dense \vggto on dynamic scenes down to a 5\% key budget.} DAVIS~\cite{pont2017davis} horsejump-high and lucia, each given as an unordered set of 50 frames.}
  \label{fig:qual more2}
\end{figure*}

\vggto also reconstructs dynamic scenes given as unordered sets of frames. On DAVIS~\cite{pont2017davis} horsejump-high and lucia (\cref{fig:qual more2}), \ours stays close to dense \vggto down to a 5\% key budget.

\clearpage

\end{document}